\documentclass[11pt]{article}

\PassOptionsToPackage{table}{xcolor}

\usepackage[preprint]{acl}

\usepackage{times}
\usepackage{latexsym}
\usepackage[T1]{fontenc}
\usepackage[utf8]{inputenc}
\usepackage{microtype}
\usepackage{inconsolata}
\usepackage{graphicx}

\usepackage{amsmath}
\usepackage{amssymb}
\usepackage{booktabs}
\usepackage{multirow}

\usepackage{enumitem}
\usepackage{subcaption}
\usepackage{colortbl}
\usepackage[most]{tcolorbox}
\usepackage{tabularx}
\usepackage{array}
\usepackage{fontawesome5}

\definecolor{rootC}{HTML}{2E3440}
\definecolor{conC}{HTML}{3B6EA8}   
\definecolor{augC}{HTML}{C0713A}   
\definecolor{strC}{HTML}{3C8D6E}   
\definecolor{citeblue}{RGB}{61,114,169}
\definecolor{memrxgray}{gray}{0.94}
\definecolor{upC}{HTML}{7FAECF}\definecolor{downC}{HTML}{E9A06B}

\newcommand{\route}{{\color{citeblue}\faCodeBranch}}
\newcolumntype{Y}{>{\raggedright\arraybackslash}X}

\newcommand{\slot}[1]{\textit{$\langle$#1$\rangle$}}
\newtcblisting{promptbox}[1]{
listing only, breakable, enhanced,
colback=gray!4, colframe=gray!55, boxrule=0.4pt, arc=1pt,
left=4pt, right=4pt, top=2pt, bottom=2pt,
title={\small #1}, fonttitle=\bfseries, coltitle=black,
colbacktitle=gray!15,
listing options={basicstyle=\ttfamily\scriptsize, breaklines=true,
  breakatwhitespace=true, columns=fullflexible, keepspaces=true,
  showstringspaces=false, escapeinside={(*}{*)}}}

\newcommand{\method}{{MemRx}}
\newcommand{\raw}{\textsc{Raw}}
\newcommand{\consolidate}{\textsc{Consolidate}}
\newcommand{\augment}{\textsc{Augment}}
\newcommand{\structure}{\textsc{Structure}}

\makeatletter
\def\section{\@startsection{section}{1}{\z@}{-1.1ex plus -0.4ex minus -.2ex}{0.7ex plus 0.2ex minus .1ex}{\large\bfseries\raggedright}}
\def\subsection{\@startsection{subsection}{2}{\z@}{-0.9ex plus -0.4ex minus -.2ex}{0.4ex plus .1ex}{\normalsize\bfseries\raggedright}}
\makeatother
\AtBeginDocument{%
  \setlength{\abovedisplayskip}{4pt plus 1pt minus 2pt}%
  \setlength{\belowdisplayskip}{4pt plus 1pt minus 2pt}%
  \setlength{\abovedisplayshortskip}{0pt plus 1pt}%
  \setlength{\belowdisplayshortskip}{2pt plus 1pt minus 1pt}}

\title{One View Does Not Fit All: Adaptive Memory Transformation Routing for LLM Agents}

\author{Zhenyu Lei \and Jundong Li \\
  University of Virginia \\
  \texttt{\{vjd5zr,jundong\}@virginia.edu}}

\begin{document}

\maketitle

\begin{abstract}
Long-term memory enables language agents to retain information beyond a bounded context window. Existing systems typically transform interaction histories through consolidation, augmentation, or relational structuring, applying a fixed transformation across queries. We show that these transformations offer complementary benefits: each improves some queries while degrading others, and no single transformation consistently dominates. This finding motivates \textbf{\method{}}, a memory-aware router that selects among raw and transformed memory views for each query. However, routing based solely on the query and answer-level supervision is insufficient: the query does not reveal how relevant evidence is organized in memory, while answer scores overlook evidence quality and can be sensitive to wording. \textbf{\method{}} addresses these limitations through two components. Probe-Conditioned Routing (PCR) combines query representations with memory-state signals extracted from a lightweight retrieval probe to estimate each view’s utility. Dual-Level Utility Supervision (DUS) integrates LLM judgments of evidence sufficiency and answer correctness with gold-answer F1, giving greater weight to judge signals when F1 poorly distinguishes candidate views. At inference time, \textbf{\method{}} executes only on the selected view and requires a single LLM call. Experiments on LoCoMo and PerLTQA demonstrate the benefits of adaptive transformation selection, with gains of up to 1.85 average F1 points over the strongest fixed transformation on LoCoMo.
\end{abstract}

\section{Introduction}
\label{sec:introduction}

Long-term memory is becoming a foundational component of LLM-based agents: by accumulating and retrieving past experience, agents maintain continuity across sessions beyond a bounded context window~\citep{zhang2025survey, wu2025human, packer2023memgpt, park2023generative}.
However, storing interaction histories verbatim is often insufficient: as memory grows, relevant evidence becomes interspersed with redundant details and fragmented across episodes, making it difficult to retrieve and to use in downstream reasoning~\citep{pan2025secom, wang2025recursively}.

\begin{table}[t]
\centering
\small
\renewcommand{\arraystretch}{1.05}
\setlength{\tabcolsep}{7pt}
\begin{tabular}{l ccc}
\toprule
\textbf{System} & \textbf{\color{conC!80!black}Consol.} & \textbf{\color{augC!80!black}Augment.} & \textbf{\color{strC!80!black}Struct.} \\
\midrule
\textsc{MemoryBank} & \textcolor{conC}{\rule{1.25ex}{1.25ex}} & \textcolor{black!22}{$\cdot$} & \textcolor{black!22}{$\cdot$} \\
\textsc{MemInsight} & \textcolor{black!22}{$\cdot$} & \textcolor{augC}{\rule{1.25ex}{1.25ex}} & \textcolor{black!22}{$\cdot$} \\
\textsc{Zep} & \textcolor{black!22}{$\cdot$} & \textcolor{black!22}{$\cdot$} & \textcolor{strC}{\rule{1.25ex}{1.25ex}} \\
\textsc{\textsc{Mem0}} & \textcolor{conC}{\rule{1.25ex}{1.25ex}} & \textcolor{black!22}{$\cdot$} & \textcolor{strC}{\rule{1.25ex}{1.25ex}} \\
\textsc{A-Mem} & \textcolor{black!22}{$\cdot$} & \textcolor{augC}{\rule{1.25ex}{1.25ex}} & \textcolor{black!22}{$\cdot$} \\
\textsc{\textsc{LightMem}} & \textcolor{conC}{\rule{1.25ex}{1.25ex}} & \textcolor{black!22}{$\cdot$} & \textcolor{black!22}{$\cdot$} \\
\textsc{\textsc{SimpleMem}} & \textcolor{conC}{\rule{1.25ex}{1.25ex}} & \textcolor{black!22}{$\cdot$} & \textcolor{black!22}{$\cdot$} \\
\midrule
\textbf{\method{} (Ours)} & {\color{conC}\faCodeBranch} & {\color{augC}\faCodeBranch} & {\color{strC}\faCodeBranch} \\
\bottomrule
\end{tabular}
\caption{Representative memory systems and the transformation families they adopt.
\route: \method{} adaptively routes each query to the most suitable transformation.}
\label{tab:transformation_taxonomy}
\end{table}

To address these challenges, prior work has developed a wide range of mechanisms that transform memories before retrieval and reasoning~\citep{du2025rethinking, zeng2024structural}.
Despite differences in implementation, these mechanisms can be grouped into three families according to how they modify raw memories (Table~\ref{tab:transformation_taxonomy}).
\emph{Consolidation} summarizes past experience to reduce redundancy while preserving salient information~\citep{tan2025prospect, zhong2024memorybank}.
\emph{Augmentation} enriches individual memories with additional cues, such as keywords, attributes, or contextual annotations, to improve their retrievability~\citep{salama2025meminsight}.
\emph{Structuring} explicitly models relations among memories, enabling retrieval to assemble evidence distributed across multiple episodes~\citep{gutierrez2024hipporag, rasmussen2025zep}.
Existing memory systems typically apply a fixed transformation to all queries, implicitly treating transformation as a generally beneficial component of the memory pipeline.
Yet recent evidence suggests that transformation can degrade performance relative to retaining raw memories~\citep{yuan2026diagnosing, zeng2024structural}.
This raises a fundamental question: \emph{Is memory transformation actually beneficial?}

In this paper, we show that the answer depends on the query.
Different transformations serve different information needs: no single transformation consistently outperforms the others, and none is uniformly ineffective across queries.
Transformation failures may therefore reflect a mismatch between the applied transformation and the query's information needs rather than an inherent weakness of the transformation itself.
This shifts the objective from identifying a globally optimal transformation to selecting the most suitable one for each query, i.e., routing.
Realizing this approach requires answering two questions: \emph{what information should guide the selection}, and \emph{what signal should supervise it}?
Since the query expresses the information need and answer quality measures task success, a straightforward approach is to train a query-based router with answer-level supervision.

However, our preliminary study shows that this approach fails to outperform the best fixed transformation, which points to two limitations.
First, \emph{the query alone is an incomplete basis for selection}.
A query specifies what information is needed, but not how the relevant evidence is represented or distributed in memory.
The same query may require no transformation when its evidence is concentrated in a few readily retrievable memories, yet benefit from augmentation when that evidence is present but difficult to retrieve~\citep{wu2024longmemeval}.
Routing should therefore account for both the query and the state of the memory relevant to it.
Second, \emph{answer-level scores provide imperfect supervision}.
Evaluating only the final answer leaves the quality of the retrieved evidence unassessed~\citep{es2024ragas, saad2024ares}: contexts that differ substantially in relevance and sufficiency may yield similar answer scores.
Moreover, lexical metrics such as exact match and token-level F1 are sensitive to wording and may assign different scores to semantically equivalent answers.

To address these challenges, we propose \method{}, a memory-aware router that selects a transformation for each query.
To close the information gap, we introduce \textbf{Probe-Conditioned Routing (PCR)}.
Given a query, \method{} first performs a lightweight retrieval pass over raw memory and characterizes the result along four aspects: evidence concentration, dispersion, alignment with the query, and coverage.
It combines these features with the form of the query to estimate the utility of each candidate transformation, so that queries of the same form but different memory states can be routed differently.
To provide reliable training signals, we introduce \textbf{Dual-Level Utility Supervision (DUS)}, which assesses each transformation at both the context and the answer level.
An \emph{evidence judge} determines whether the transformed memory exposes relevant and sufficient evidence, and an \emph{answer judge} determines whether the generated answer matches the reference.
We anchor these judgments to gold-answer F1, yielding a target that reflects both evidence quality and answer correctness.
At inference time, \method{} requires only the lightweight probe and a single routing decision before executing the selected pipeline.
Experiments on LoCoMo and PerLTQA show that \method{} outperforms raw-memory retrieval, fixed-transformation baselines, and existing memory systems, improving average F1 over the strongest fixed transformation by up to 1.85 points.

\section{Preliminaries}
\label{sec:preliminary}

\begin{figure*}[t]
    \centering
    \begin{subfigure}[c]{0.425\textwidth}
        \centering
        \includegraphics[width=\linewidth,keepaspectratio]{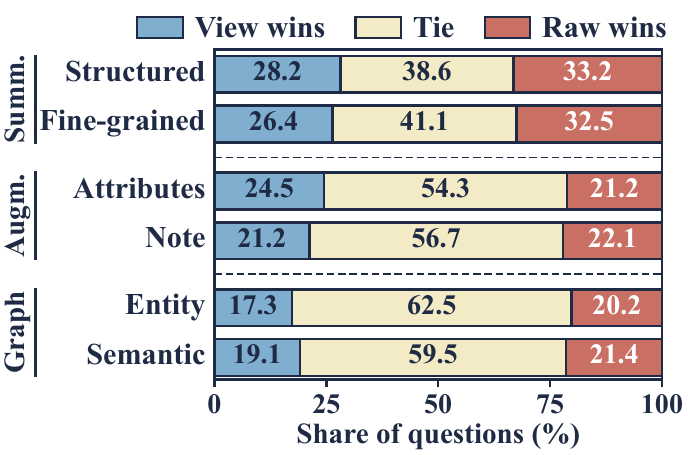}
        \caption{Per-query win, tie, and loss rates of each transformed view relative to raw memory.}
        \label{fig:win_tie_loss}
    \end{subfigure}
    \hfill
    \begin{subfigure}[c]{0.555\textwidth}
        \centering
        \includegraphics[width=\linewidth,keepaspectratio]{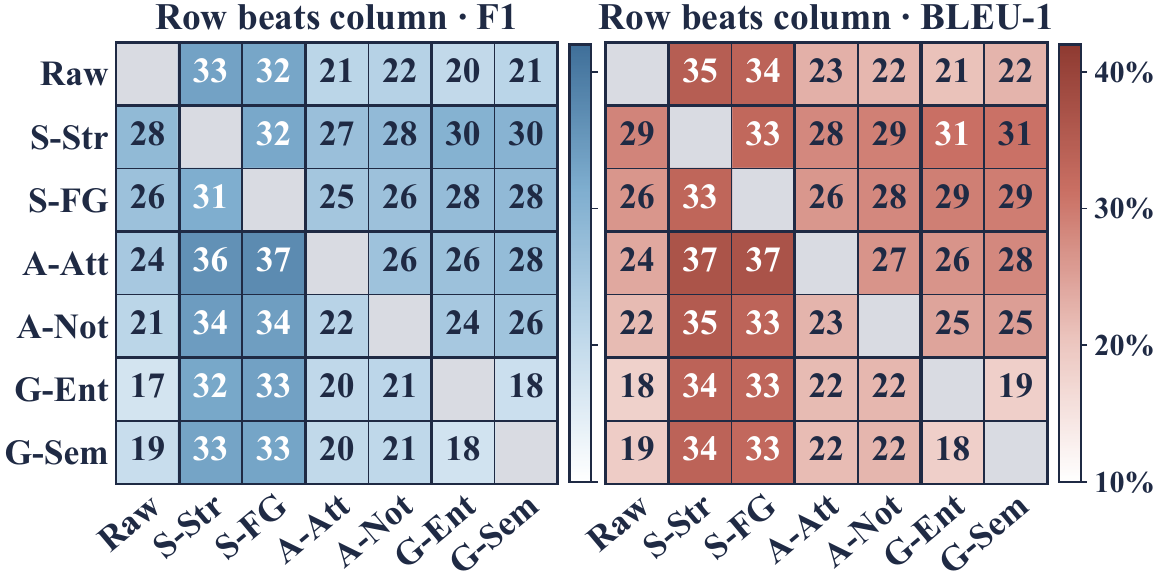}
        \caption{Pairwise comparison between memory views: share of questions where the row view beats the column view.}
        \label{fig:view_performance}
    \end{subfigure}
    \caption{Per-query comparison of memory views on the LoCoMo subset.}
    \label{fig:preliminary_results}
\end{figure*}

\begin{table*}[t]
\centering
\small
\renewcommand{\arraystretch}{1.1}
\setlength{\tabcolsep}{4pt}
\newcolumntype{R}{>{\columncolor{citeblue!9}}c}
\resizebox{\linewidth}{!}{%
\begin{tabular}{l c cc cc cc RRRRR}
\toprule
 & \multirow{2}{*}{\textbf{Raw}}
 & \multicolumn{2}{c}{\textbf{\color{conC!80!black}Consolidation}}
 & \multicolumn{2}{c}{\textbf{\color{augC!80!black}Augmentation}}
 & \multicolumn{2}{c}{\textbf{\color{strC!80!black}Structuring}}
 & \multicolumn{5}{R}{\textbf{\color{citeblue}Router}} \\
\cmidrule(lr){3-4}\cmidrule(lr){5-6}\cmidrule(lr){7-8}\cmidrule(lr){9-13}
 & & S-Str & S-FG & A-Att & A-Not & G-Ent & G-Sem
 & Random & Judge & ICL & Clf. & \textit{\color{black!45}Oracle} \\
\midrule
F1     & 39.10 & \cellcolor{downC!14}38.19 & \cellcolor{downC!36}36.68 & \cellcolor{upC!11}\textbf{39.84} & \cellcolor{downC!5}38.80 & \cellcolor{downC!3}38.89 & \cellcolor{downC!6}38.72
       & \cellcolor{downC!8}38.60 & \cellcolor{upC!10}\textbf{39.76} & \underline{39.03} & \cellcolor{downC!3}38.89 & \textit{\color{black!45}54.33} \\
BLEU-1 & 31.60 & \cellcolor{downC!13}30.71 & \cellcolor{downC!29}29.68 & \cellcolor{upC!9}\textbf{32.19} & \cellcolor{downC!9}31.03 & \cellcolor{downC!7}31.14 & \cellcolor{downC!3}31.39
       & \cellcolor{downC!7}31.11 & \cellcolor{upC!8}\textbf{32.13} & \underline{31.61} & \cellcolor{downC!7}31.15 & \textit{\color{black!45}44.44} \\
\bottomrule
\end{tabular}%
}
\caption{Average F1 and BLEU-1 (\%) of individual memory views and routing strategies on the LoCoMo subset.
\textbf{Bold}: best; \underline{underline}: second best. Gray: oracle upper bound. Shading: \colorbox{downC!30}{below} or \colorbox{upC!30}{above} raw memory.}
\label{tab:transform_router}
\end{table*}

\subsection{Long-Term Memory Pipeline}
\label{sec:pipeline}

We study long-horizon conversational memory.
Let $H=(h_1,\ldots,h_T)$ denote an interaction history and $\mathcal{Q}=\{(q_j,y_j)\}_{j=1}^{N}$ a set of query--answer pairs grounded in $H$; we write $(q,y)$ for a generic pair.
A chunking function $C$ partitions the history into raw memory chunks, and a transformation $F_v$ maps them to a \emph{memory view}:
\begin{equation}
    \begin{aligned}
    \mathcal{M}^{(\raw)} &= C(H) = \{m_i\}_{i=1}^{n},\\
    \mathcal{M}^{(v)} &= F_v\!\left(\mathcal{M}^{(\raw)}\right),
    \end{aligned}
    \label{eq:views}
\end{equation}
where $v \in \mathcal{V} = \{\raw,\allowbreak\consolidate,\allowbreak\augment,\allowbreak\structure\}$ and $F_{\raw}$ is the identity.
Given a query $q$, a retriever $R_v$ selects a context from view $v$ under a budget $\beta$, specified as an entry limit $K$, and a fixed reader $G$ generates an answer:
\begin{equation}
    \begin{aligned}
    \mathcal{C}^{(v)}_q &= R_v\!\left(q,\mathcal{M}^{(v)};\beta\right),\\
    \hat{y}^{(v)}_q &= G\!\left(q,\mathcal{C}^{(v)}_q\right).
    \end{aligned}
    \label{eq:pipeline}
\end{equation}
The default retriever $R_{\raw}$ performs dense retrieval with a text encoder; throughout, $e_x$ denotes the embedding of a text $x$ under this encoder.
Transformed views may extend $R_{\raw}$ with view-specific indexing (Section~\ref{sec:transformation}), but all views share the same history, encoder, budget $\beta$, and reader $G$.
Our objective is to learn a routing policy $\rho:q\mapsto v\in\mathcal{V}$ that maximizes expected answer quality:
\begin{equation}
    \max_{\rho}\;
    \mathbb{E}_{(q,y)\sim\mathcal{Q}}
    \Big[\operatorname{score}\big(\hat{y}^{(\rho(q))}_q,\,y\big)\Big],
    \label{eq:objective}
\end{equation}
where $\operatorname{score}(\cdot,\cdot)$ is a task-specific metric (token-level F1 unless stated otherwise).
The policy may inspect $\mathcal{M}^{(\raw)}$ when making its decision; we suppress this dependence for brevity.

\subsection{A Taxonomy of Memory Transformations}
\label{sec:transformation}

We categorize memory transformations by how they modify the representation available to retrieval: \emph{consolidation} compresses existing content, \emph{augmentation} adds auxiliary cues, and \emph{structuring} encodes relations among memories.
Table~\ref{tab:transformation_taxonomy} summarizes representative systems.

\noindent\textbf{Consolidation.}
Consolidation replaces raw chunks with compact summaries, $\mathcal{M}^{(\consolidate)} = \bigcup_{i=1}^{n} S(m_i)$, where $S$ is a summarization operator that maps each chunk independently to one or more summaries.
By filtering redundant details, consolidation yields a more concise representation but may discard fine-grained evidence.

\noindent\textbf{Augmentation.}
Augmentation retains raw content while enriching it with auxiliary information, $\mathcal{M}^{(\augment)} = \{m_i \oplus A(m_i)\}_{i=1}^{n}$, where $A$ is a cue-generation operator and $\oplus$ denotes concatenation.
Auxiliary cues, such as keywords, entities, temporal labels, or contextual descriptions, make implicit information more accessible to retrieval, whereas noisy cues may add spurious matches.

\noindent\textbf{Structuring.}
Structuring represents associations among memory chunks, $\mathcal{M}^{(\structure)} = (\mathcal{M}^{(\raw)},\mathcal{E})$, where $\mathcal{E}\subseteq\mathcal{M}^{(\raw)}\times\mathcal{M}^{(\raw)}$ is a set of edges linking related chunks.
The resulting graph keeps raw chunks as nodes and encodes relations such as shared entities, temporal proximity, or semantic relatedness as edges.
It supports the retrieval of distributed evidence, although weak or overly broad edges may add irrelevant context.

\subsection{Preliminary Experiments}
\label{sec:preliminary-results}

To examine whether memory transformation is beneficial, we compare transformed views against raw memory at the level of individual queries rather than only in aggregate.

\noindent\textbf{Setup.}
We conduct the study on a subset of LoCoMo~\citep{maharana2024evaluating} and fix the history, chunking function $C$, budget $\beta$, and reader $G$ across views (Section~\ref{sec:pipeline}), so that differences in answer quality arise only from the memory representation.
We report token-level F1 and BLEU-1 against the reference answers.
In per-query comparisons, a view \emph{wins} (resp.\ \emph{loses}) against another if its answer obtains a strictly higher (resp.\ lower) score on that query; otherwise the pair is a \emph{tie}.
Further details are provided in Appendix~\ref{app:prelim}.

\noindent\textbf{Transformation instantiations.}
To test whether our findings generalize beyond a single implementation, we evaluate two instantiations of each family alongside raw memory, yielding an extended candidate set $\mathcal{V}^{+}$ of seven views: single-restatement (S-Str) and fine-grained (S-FG) summaries for \emph{consolidation}, attribute-based (A-Att) and note-based (A-Not) annotations for \emph{augmentation}, and entity--semantic (G-Ent) and semantic-only (G-Sem) graphs for \emph{structuring}.
Appendix~\ref{app:transformations} details their construction and retrieval.

\noindent\textbf{Observation 1: Every transformation helps some queries and hurts others.}
Figure~\ref{fig:win_tie_loss} compares each transformed view with raw memory query by query.
No transformation is uniformly beneficial or uniformly harmful.
Even A-Att, the strongest view on average (Table~\ref{tab:transform_router}), is worse than raw memory on 21\% of queries.
Conversely, G-Sem, whose average F1 falls below that of raw memory, still improves the answer on 19\% of queries.
The small average gains over raw memory therefore hide large per-query gains and losses that nearly cancel out.
The profiles also differ by family: consolidation changes the answer most often (59--61\% non-ties), whereas augmentation and structuring alter fewer answers (38--46\%).

\noindent\textbf{Observation 2: Different transformations succeed on different queries.}
Figure~\ref{fig:view_performance} shows that no view dominates another, so the views are complementary rather than redundant.
An oracle that selects the best view per query reaches 54.33 F1 (Table~\ref{tab:transform_router}), which is 15.23 points above raw memory and 14.49 points above the best fixed transformation.
The complementarity also aligns with the transformation families.
Instantiations of the same family exhibit similar win/tie/loss profiles against raw memory (Figure~\ref{fig:win_tie_loss}) and nearly parallel rows in the pairwise comparison (Figure~\ref{fig:view_performance}), which motivates routing over one representative per family.

\noindent\textbf{Observation 3: Naive routing captures only a small fraction of the headroom.}
We evaluate four simple routers over $\mathcal{V}^{+}$ (Appendix~\ref{app:prelim}): uniform \emph{Random} selection, an LLM \emph{Judge} prompted with the query and view descriptions, the same prompt with in-context examples (\emph{ICL}), and a classifier on query embeddings trained on per-view correctness (\emph{Clf.}).
As shown in Table~\ref{tab:transform_router}, all prompted and learned routers outperform random selection (38.60 F1), confirming that the query carries some signal about which transformation is suitable.
However, none surpasses the best fixed transformation (A-Att, 39.84 F1): Judge comes closest (39.76 F1) only because it routes 97.7\% of the queries to A-Att, effectively acting as a fixed policy.
Most notably, Clf.\ underperforms the unsupervised Judge (38.89 vs.\ 39.76 F1) despite being trained directly on answer-level supervision.
We attribute this failure to the two limitations identified in Section~\ref{sec:introduction}, which motivate the two components of \method{} (Section~\ref{sec:method}).
In the remainder of the paper, we retain S-Str, A-Att, and G-Ent alongside raw memory as representatives of their families, which defines the four-view action space $\mathcal{V}$.
These canonical instantiations reflect standard paradigms in recent memory systems, namely, disambiguated fact compression~\citep{zhong2024memorybank,liu2026simplemem}, attribute-enriched indexing~\citep{salama2025meminsight,xu2026mem}, and chunk-level entity--semantic graphs~\citep{xu2026mem,wu2026gam,zhang2025bridging}.

\section{Method}
\label{sec:method}

\begin{figure*}[t]
    \centering
    \includegraphics[width=\linewidth]{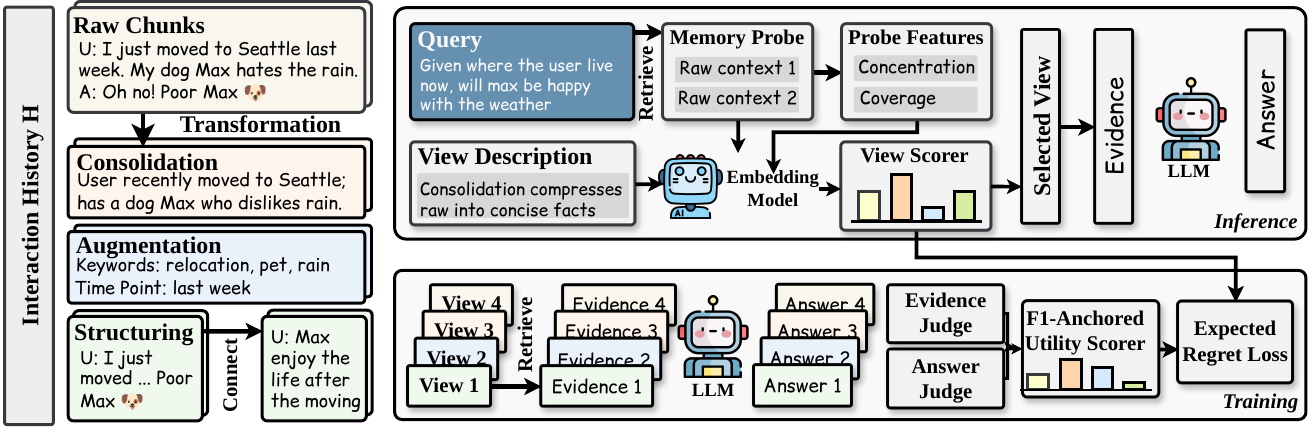}
    \caption{Overview of \method{}.}
    \label{fig:method}
\end{figure*}

\method{} (Figure~\ref{fig:method}) addresses the two limitations with two components.
\textbf{Probe-Conditioned Routing} (PCR; Section~\ref{sec:pcr}) conditions the routing decision on how the query's evidence is organized in memory, observed through a single lightweight retrieval pass.
\textbf{Dual-Level Utility Supervision} (DUS; Section~\ref{sec:dus}) builds training targets that assess each view by the evidence it exposes and the answer it yields, anchored to gold-answer F1.
The router is trained offline and executes only the selected view at inference.

\subsection{Probe-Conditioned Routing}
\label{sec:pcr}

PCR complements the query with a compact description of the surrounding memory state, so the router can distinguish queries of the same form whose evidence is organized differently.

\noindent\textbf{Memory probe.}
To diagnose the unmodified accessibility of evidence before committing to any transformation, \method{} first performs a lightweight dense retrieval pass over raw memory:
\begin{equation}
    \begin{aligned}
    \mathcal{P}_q &= \{(m_i, r_i)\}_{i=1}^{K_p}\\
                  &= R_{\raw}\!\left(q,\mathcal{M}^{(\raw)};K_p\right),
    \end{aligned}
    \label{eq:probe}
\end{equation}
where $m_i$ are the retrieved chunks indexed by rank and $r_1\ge\cdots\ge r_{K_p}$ are their similarity scores. Probing $\mathcal{M}^{(\raw)}$ avoids view-specific bias while allowing $\mathcal{P}_q$ to be directly reused whenever \raw{} is selected; even if raw retrieval misses the target evidence, the resulting failure pattern may still signal the need for a transformation like \augment{}.

\noindent\textbf{Memory-state features.}
Rather than merely feeding noisy raw text to the router, we summarize $\mathcal{P}_q$ as a progressive diagnostic of retrieval sufficiency.
We standardize probe scores by their within-query standard deviation $\sigma_q$ as $\tilde{r}_i = r_i/\sigma_q$ and define retrieval weights $\pi_i=\exp(\tilde{r}_i)/\sum_{j=1}^{K_p}\exp(\tilde{r}_j)$, yielding seven scale-invariant features:
\begin{itemize}[leftmargin=*,nosep]
    \item \textbf{Alignment} first tests whether the retrieved set actually grounds the query rather than returning off-topic noise, measured by cosine similarity to the weighted centroid $f_{\mathrm{ali}}=\cos(e_q,\bar{e}_{\mathcal{P}_q})$, where $\bar{e}_{\mathcal{P}_q}=\sum_{i=1}^{K_p}\pi_i e_{m_i}$. Low alignment exposes a semantic mismatch where raw retrieval fails.
    \item \textbf{Concentration} next checks, when relevant candidates are present, whether a single top-ranked chunk dominates the ranking, comparing its normalized score $\tilde{r}_1$ against both the second-ranked chunk ($f_{\mathrm{mar}}=\tilde{r}_1-\tilde{r}_2$) and the list average ($f_{\mathrm{dec}}=\tilde{r}_1-\frac{1}{K_p}\sum_{i=1}^{K_p}\tilde{r}_i$). High concentration indicates localized, readily accessible evidence.
    \item \textbf{Dispersion} then examines how support is spread across the remaining candidates, separating score spread ($f_{\mathrm{eff}}=\exp(-\sum_{i=1}^{K_p}\pi_i\log\pi_i)/K_p$) from pairwise content overlap ($f_{\mathrm{red}}=\frac{2}{K_p(K_p-1)}\sum_{1\le i<j\le K_p}\cos(e_{m_i},e_{m_j})$). High $f_{\mathrm{eff}}$ paired with low $f_{\mathrm{red}}$ distinguishes multi-episode evidence from near-duplicates.
    \item \textbf{Coverage} finally checks at the lexical level whether query terms appear together or across separate chunks, using each chunk's content-token overlap $c_i=|\mathcal{T}(q)\cap\mathcal{T}(m_i)|/|\mathcal{T}(q)|$, where $\mathcal{T}(\cdot)$ denotes a text's content-token set. Comparing peak single-chunk coverage ($f_{\mathrm{cov}}=\max_{1\le i\le K_p} c_i$) against the multi-chunk union gain ($f_{\mathrm{gap}}=|\mathcal{T}(q)\cap\bigcup_{i=1}^{K_p}\mathcal{T}(m_i)|/|\mathcal{T}(q)|-f_{\mathrm{cov}}$) reveals whether evidence is fragmented when embedding similarity appears adequate.
\end{itemize}
We collect these features into $\phi_q=[f_{\mathrm{mar}},$ $f_{\mathrm{dec}},f_{\mathrm{eff}},f_{\mathrm{red}},f_{\mathrm{ali}},f_{\mathrm{cov}},f_{\mathrm{gap}}]\in\mathbb{R}^{7}$, computed directly from existing probe scores and embeddings.

\noindent\textbf{Routing state.}
The router input combines what the query asks for with what the memory offers.
With only a few hundred training queries, a dense query embedding mostly encodes the topic of a question, which generalizes poorly to unseen conversations (Section~\ref{sec:experiment}).
We therefore describe the query by its form: a binary vector $\psi_q\in\{0,1\}^{7}$ whose entries indicate, through surface patterns, whether the question asks for a time, a person, a place, a reason, a quantity, an object, or a hypothetical judgment (Appendix~\ref{app:memrx}).
The routing state pairs this descriptor with the memory-state features:
\begin{equation}
    {x_q = \big(\psi_q,\;\phi_q\big),}
    \label{eq:routing-state}
\end{equation}
where both parts are standardized with training-set statistics.
Queries of the same form can thus be routed differently under different memory states.

\noindent\textbf{View-aware scorer.}
Instead of treating views as anonymous class labels, \method{} represents each view $v$ by the embedding $e_{d_v}$ of a short natural-language description $d_v$ (Appendix~\ref{app:view-descriptions}), and scores every query--view pair from the routing state $x_q=(\psi_q,\phi_q)$ with a shared network:
\begin{equation}
    \begin{aligned}
    h_q&=\mathrm{ReLU}(W_x {\psi_q}),\\
    h_v&=\mathrm{ReLU}(W_d\, e_{d_v}),\\
    s_{\theta}(x_q,v)&=g\!\left([\,h_q;\;h_v;\;h_q\odot h_v\,]\right){\,+\,b_{\theta}(x_q,v),}\\
    {b_{\theta}(x_q,v)}&{=(W_p\,\phi_q)^{\top}(W_e\, e_{d_v}),}
    \end{aligned}
    \label{eq:scorer}
\end{equation}
where $g$ is a small MLP and $\odot$ denotes the element-wise product, which captures the interaction between the query form and the transformation.
The \emph{probe branch} $b_{\theta}$ adds a correction to the score of each view that depends on the memory state; it is a low-rank bilinear term between $\phi_q$ and the view embedding.
$\theta=\{W_x,W_d,g,W_p,W_e\}$ collects the trainable parameters.
The routing distribution over views is
\begin{equation}
    p_{\theta}(v\mid q)=\frac{\exp\big(s_{\theta}(x_q,v)\big)}{\sum_{v'\in\mathcal{V}}\exp\big(s_{\theta}(x_q,v')\big)}.
    \label{eq:router-prob}
\end{equation}

\subsection{Dual-Level Utility Supervision}
\label{sec:dus}

Training the router requires an estimate of the utility of each view for each query.
Gold-answer F1 alone provides limited signal: it does not reflect whether a view actually exposes the relevant evidence, and it scores semantically equivalent answers differently depending on their wording.
DUS therefore evaluates each view with LLM judges at two levels, the retrieved context and the generated answer, and combines them with F1.
For each query $q\in\mathcal{Q}_{\mathrm{train}}$, we execute every view offline to obtain its context $\mathcal{C}^{(v)}_q$ and answer $\hat{y}^{(v)}_q$ (Equation~\ref{eq:pipeline}) and assess them with two judges.

\noindent\textbf{Evidence judge (context level).}
The evidence judge receives $(q,y,\mathcal{C}^{(v)}_q)$ and decides whether a reader given this context could derive the reference answer $y$.
Its rubric requires sufficiency: every essential part of a compositional answer must be supported.
The rubric further specifies how to handle short commonsense inferences, unanswerable questions, and conflicting statements.

\noindent\textbf{Answer judge (answer level).}
The answer judge receives $(q,y,\hat{y}^{(v)}_q)$ and decides whether the generated answer conveys the same information as the reference, regardless of wording, length, or date format.
Its rubric rejects answers that are coarser than the reference, omit an essential element, hedge, or abstain when an answer exists.

The two judges capture complementary failure modes: a view may expose sufficient evidence that the reader fails to use, or the reader may guess a matching answer from a context that lacks the evidence.
Both judges return a binary verdict and are not told which view produced their input.
We take the probability of an affirmative verdict as the judge score, giving $J^{\mathrm{ev}}_{q,v},J^{\mathrm{cor}}_{q,v}\in[0,1]$, and combine them into a judge utility
\begin{equation}
    u_{q,v}=\lambda\,J^{\mathrm{ev}}_{q,v}+(1-\lambda)\,J^{\mathrm{cor}}_{q,v},
    \label{eq:judge-utility}
\end{equation}
where $\lambda\in[0,1]$ balances the two levels.
The full judge prompts are provided in Appendix~\ref{app:judge-prompts}.

\noindent\textbf{F1-anchored utility.}
We retain gold-answer F1 as the outcome anchor and let the judges determine the target where F1 does not separate the views.
Let $\mathrm{F1}_{q,v}=\mathrm{F1}(\hat{y}^{(v)}_q,y)\in[0,1]$.
For each query, we measure the F1 spread across views and interpolate between F1 and the judge utility:
\begin{equation}
    \begin{aligned}
    \alpha_q&=\min\!\Big(1,\;\tfrac{1}{\delta}\big(\max_{v\in\mathcal{V}}\mathrm{F1}_{q,v}-\min_{v\in\mathcal{V}}\mathrm{F1}_{q,v}\big)\Big),\\
    U_{q,v}&=\alpha_q\,\mathrm{F1}_{q,v}+(1-\alpha_q)\,u_{q,v},
    \end{aligned}
    \label{eq:anchored-utility}
\end{equation}
where $\delta>0$ is a threshold on the F1 spread.
When the spread is at least $\delta$, the target follows F1 exactly; when all views tie on F1, it is determined entirely by the judges; in between, the two are interpolated.

\noindent\textbf{Training objective.}
Given the target utilities, we train the scorer to minimize the expected regret of its routing distribution, i.e., the expected utility lost relative to the best view:
\begin{equation}
    \begin{aligned}
    \mathcal{L}_{\mathrm{route}}(\theta)
    ={}&\frac{1}{|\mathcal{Q}_{\mathrm{train}}|}
     \sum_{q\in\mathcal{Q}_{\mathrm{train}}}
     \sum_{v\in\mathcal{V}}
     p_{\theta}(v\mid q)\\
     &\times\Big(\max_{v'\in\mathcal{V}}U_{q,v'}-U_{q,v}\Big).
    \end{aligned}
    \label{eq:regret-loss}
\end{equation}
Under this objective, selecting a view nearly as useful as the best one incurs little loss, whereas missing a much better view is heavily penalized.
We further penalize the magnitude of the probe branch, so that the memory-state correction stays small unless the training data support it:
\begin{equation}
    {\mathcal{L}(\theta)=\mathcal{L}_{\mathrm{route}}(\theta)+\gamma\,\frac{1}{|\mathcal{Q}_{\mathrm{train}}||\mathcal{V}|}\sum_{q,v} b_{\theta}(x_q,v)^{2}.}
    \label{eq:total-loss}
\end{equation}

\begin{table*}[t]
\centering
\small
\setlength{\tabcolsep}{5.0pt}
\renewcommand{\arraystretch}{1.0}
\begin{tabular}{ll*{4}{rr}!{\color{rootC!45}\vrule width 0.5pt}rr}
\toprule
\multirow{2}{*}{\textbf{Reader}} & \multirow{2}{*}{\textbf{Method}} & \multicolumn{2}{c}{\textbf{Multi-Hop}} & \multicolumn{2}{c}{\textbf{Temporal}} & \multicolumn{2}{c}{\textbf{Open-Domain}} & \multicolumn{2}{c}{\textbf{Single-Hop}} & \multicolumn{2}{c}{\textbf{Avg.}} \\
\cmidrule(lr){3-4}\cmidrule(lr){5-6}\cmidrule(lr){7-8}\cmidrule(lr){9-10}\cmidrule(lr){11-12}
 & & \textbf{F1} & \textbf{BLEU} & \textbf{F1} & \textbf{BLEU} & \textbf{F1} & \textbf{BLEU} & \textbf{F1} & \textbf{BLEU} & \textbf{F1} & \textbf{BLEU} \\
\midrule
\multirow{9}{*}{\textbf{Qwen3-8B}} & \textsc{Mem0} & \cellcolor{downC!45}24.33 & \cellcolor{downC!45}15.64 & \cellcolor{downC!45}33.26 & \cellcolor{downC!45}22.38 & \cellcolor{downC!24}16.60 & \cellcolor{downC!44}9.88 & \cellcolor{downC!45}36.09 & \cellcolor{downC!45}23.93 & \cellcolor{downC!45}27.57 & \cellcolor{downC!45}17.96 \\
 & \textsc{A-Mem} & \cellcolor{downC!45}24.32 & \cellcolor{downC!42}18.40 & \cellcolor{downC!45}38.52 & \cellcolor{downC!43}25.90 & \cellcolor{downC!42}13.52 & \cellcolor{downC!40}10.67 & \cellcolor{downC!45}45.25 & \cellcolor{downC!45}39.19 & \cellcolor{downC!45}30.40 & \cellcolor{downC!45}23.54 \\
 & \textsc{LightMem} & \cellcolor{downC!17}30.17 & \cellcolor{downC!18}22.59 & \cellcolor{downC!32}41.48 & \cellcolor{downC!32}27.81 & \cellcolor{downC!28}15.98 & \cellcolor{downC!43}10.15 & \cellcolor{downC!22}51.32 & \cellcolor{downC!45}40.96 & \cellcolor{downC!25}34.74 & \cellcolor{downC!35}25.38 \\
 & \textsc{SimpleMem} & 33.34 & \cellcolor{downC!2}25.55 & \cellcolor{downC!5}46.22 & \cellcolor{downC!7}32.29 & \cellcolor{downC!13}18.70 & \cellcolor{downC!10}15.85 & 55.21 & \cellcolor{downC!11}47.46 & \cellcolor{downC!4}38.37 & \cellcolor{downC!7}30.29 \\
\cmidrule(lr){2-12}
 & \textcolor{rootC}{\rule{1.1ex}{1.1ex}}\,Raw & 33.18 & 25.83 & 47.15 & 33.51 & \underline{20.93} & \underline{17.71} & 55.16 & 49.36 & 39.10 & 31.60 \\
 & \textcolor{conC}{\rule{1.1ex}{1.1ex}}\,Consolidation & \cellcolor{downC!3}32.73 & \cellcolor{upC!3}26.44 & \cellcolor{upC!35}\textbf{53.29} & \cellcolor{upC!29}\textbf{38.68} & \cellcolor{downC!14}18.45 & \cellcolor{downC!14}15.18 & \cellcolor{downC!39}48.28 & \cellcolor{downC!38}42.54 & \cellcolor{downC!5}38.19 & \cellcolor{downC!5}30.71 \\
 & \textcolor{augC}{\rule{1.1ex}{1.1ex}}\,Augmentation & \cellcolor{upC!10}\underline{35.02} & \cellcolor{upC!10}\underline{27.63} & 47.16 & 33.57 & \cellcolor{downC!10}19.16 & \cellcolor{downC!9}16.14 & \cellcolor{upC!16}\underline{58.01} & \cellcolor{upC!12}\underline{51.43} & \cellcolor{upC!4}\underline{39.84} & \cellcolor{upC!3}\underline{32.19} \\
 & \textcolor{strC}{\rule{1.1ex}{1.1ex}}\,Structuring & \cellcolor{downC!4}32.46 & \cellcolor{downC!6}24.74 & \cellcolor{downC!7}45.85 & \cellcolor{downC!7}32.27 & \cellcolor{upC!16}\textbf{23.70} & \cellcolor{upC!12}\textbf{19.85} & \cellcolor{downC!9}53.53 & \cellcolor{downC!9}47.68 & 38.89 & \cellcolor{downC!3}31.14 \\
\cmidrule(lr){2-12}
 & \textbf{\method{}} & \cellcolor{upC!16}\textbf{35.99} & \cellcolor{upC!16}\textbf{28.64} & \cellcolor{upC!33}\underline{52.94} & \cellcolor{upC!28}\underline{38.46} & \cellcolor{downC!7}19.64 & \cellcolor{downC!6}16.65 & \cellcolor{upC!17}\textbf{58.17} & \cellcolor{upC!12}\textbf{51.58} & \cellcolor{upC!15}\textbf{41.69} & \cellcolor{upC!13}\textbf{33.83} \\
\midrule
\multirow{9}{*}{\textbf{Gemma3-4B}} & \textsc{Mem0} & \cellcolor{downC!19}23.31 & \cellcolor{downC!23}17.58 & \cellcolor{downC!17}32.17 & 23.56 & \cellcolor{upC!5}12.91 & \cellcolor{downC!10}8.06 & \cellcolor{downC!45}20.57 & \cellcolor{downC!45}15.70 & \cellcolor{downC!39}22.24 & \cellcolor{downC!37}16.23 \\
 & \textsc{A-Mem} & \cellcolor{downC!35}20.31 & \cellcolor{downC!43}14.08 & \cellcolor{downC!15}32.47 & \cellcolor{downC!2}22.97 & \cellcolor{downC!28}6.98 & \cellcolor{downC!19}6.50 & \cellcolor{downC!38}36.37 & \cellcolor{downC!32}30.64 & \cellcolor{downC!29}24.03 & \cellcolor{downC!24}18.55 \\
 & \textsc{LightMem} & \cellcolor{downC!2}26.21 & \cellcolor{downC!2}21.31 & \cellcolor{upC!13}37.34 & \cellcolor{upC!10}25.09 & \cellcolor{upC!16}14.75 & \cellcolor{upC!5}10.63 & \cellcolor{downC!13}40.71 & \cellcolor{downC!28}31.24 & \cellcolor{upC!3}29.75 & \cellcolor{downC!4}22.07 \\
 & \textsc{SimpleMem} & \cellcolor{upC!4}\textbf{27.30} & \cellcolor{downC!9}20.16 & \cellcolor{downC!19}31.65 & \cellcolor{downC!13}21.02 & 12.14 & \cellcolor{downC!11}7.82 & \cellcolor{downC!45}32.97 & \cellcolor{downC!45}27.58 & \cellcolor{downC!18}26.02 & \cellcolor{downC!20}19.15 \\
\cmidrule(lr){2-12}
 & \textcolor{rootC}{\rule{1.1ex}{1.1ex}}\,Raw & 26.61 & 21.72 & 35.11 & 23.39 & 11.96 & 9.81 & 43.04 & 36.25 & 29.18 & 22.79 \\
 & \textcolor{conC}{\rule{1.1ex}{1.1ex}}\,Consolidation & 26.53 & 21.73 & \cellcolor{upC!45}\textbf{43.53} & \cellcolor{upC!38}\textbf{30.16} & \cellcolor{upC!21}\textbf{15.69} & \cellcolor{upC!15}\underline{12.48} & \cellcolor{downC!40}35.89 & \cellcolor{downC!41}28.91 & \cellcolor{upC!7}\underline{30.41} & \cellcolor{upC!3}23.32 \\
 & \textcolor{augC}{\rule{1.1ex}{1.1ex}}\,Augmentation & \cellcolor{upC!3}27.11 & \cellcolor{upC!2}\textbf{22.02} & \cellcolor{upC!4}35.81 & \cellcolor{upC!2}23.74 & 12.12 & \cellcolor{downC!2}9.41 & \cellcolor{upC!16}\textbf{45.85} & \cellcolor{upC!12}\textbf{38.36} & \cellcolor{upC!6}30.22 & \cellcolor{upC!3}\underline{23.38} \\
 & \textcolor{strC}{\rule{1.1ex}{1.1ex}}\,Structuring & \cellcolor{downC!2}26.20 & \cellcolor{downC!4}20.93 & \cellcolor{downC!6}34.10 & \cellcolor{downC!4}22.64 & \cellcolor{upC!20}\underline{15.46} & \cellcolor{upC!19}\textbf{13.13} & 42.95 & 36.12 & \cellcolor{upC!3}29.68 & \cellcolor{upC!2}23.21 \\
\cmidrule(lr){2-12}
 & \textbf{\method{}} & \cellcolor{upC!3}\underline{27.15} & \underline{21.95} & \cellcolor{upC!45}\underline{43.13} & \cellcolor{upC!35}\underline{29.67} & 11.89 & \cellcolor{downC!4}9.03 & \cellcolor{upC!13}\underline{45.37} & \cellcolor{upC!9}\underline{37.87} & \cellcolor{upC!15}\textbf{31.89} & \cellcolor{upC!10}\textbf{24.63} \\
\bottomrule
\end{tabular}
\caption{F1 and BLEU-1 by query category. \textbf{Bold}: best; \underline{underline}: second best. Cells are shaded by how far they \colorbox{downC!30}{fall below} or \colorbox{upC!30}{rise above} Raw with the same reader.}
\label{tab:main_results}
\end{table*}

\begin{figure*}[t]
    \centering
    \includegraphics[width=\linewidth]{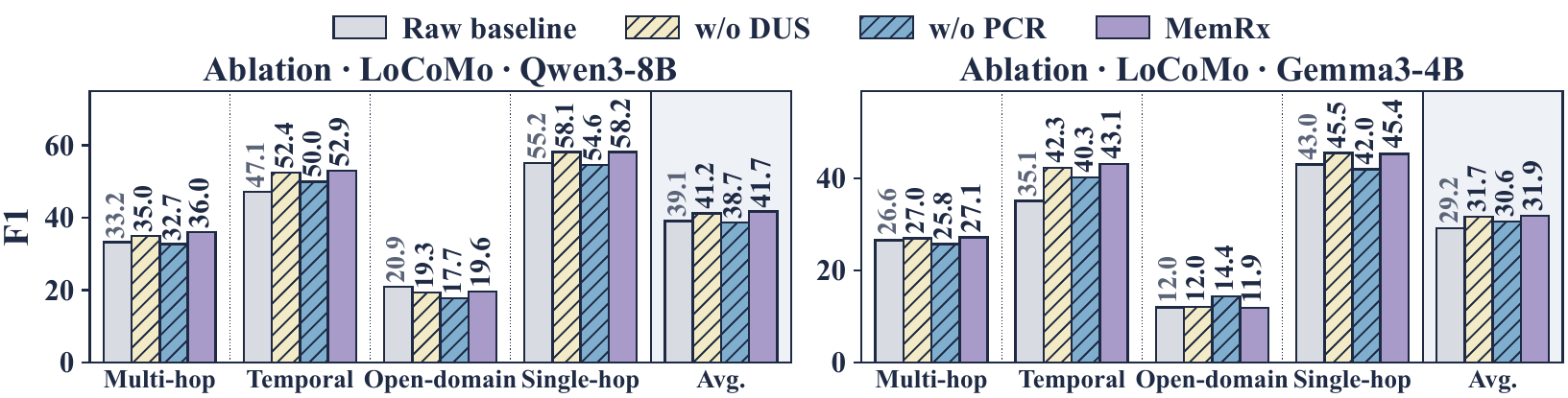}
    \caption{Ablation study (F1). w/o PCR: query embedding only; w/o DUS: F1-only targets; Baseline: raw memory.}
    \label{fig:ablation}
\end{figure*}

\subsection{Inference}
\label{sec:inference}

At inference time, neither the reference answer nor the judges are required.
For a new query $q$, \method{} retrieves the probe $\mathcal{P}_q$ (Equation~\ref{eq:probe}), constructs the routing state $x_q$ (Equation~\ref{eq:routing-state}), and selects
\begin{equation}
    \begin{aligned}
    \hat{v}_q&=\arg\max_{v\in\mathcal{V}}\, s_{\theta}(x_q,v),\\
    \hat{y}_q&=G\!\left(q,\,R_{\hat{v}_q}\!\left(q,\mathcal{M}^{(\hat{v}_q)};\beta\right)\right).
    \end{aligned}
    \label{eq:inference}
\end{equation}
The online overhead over a fixed-transformation system is thus the probe retrieval and one forward pass of the scorer; each query still requires exactly one reader call, and all judge calls occur offline.

\section{Experiments}
\label{sec:experiment}

We address four research questions.
\textbf{RQ1:} Does \method{} outperform raw memory, fixed transformations, and existing memory systems?
\textbf{RQ2:} How much do PCR and DUS each contribute?
\textbf{RQ3:} How do its routing decisions compare with the utility-optimal view?
\textbf{RQ4:} How sensitive is it to the hyperparameters?

\subsection{Experimental Setting}

We evaluate on LoCoMo~\citep{maharana2024evaluating} and PerLTQA~\citep{du2024perltqa}, splitting conversations 2:1:7 into training, validation, and test sets and reporting token-level F1 and BLEU-1 on the test split.
The action space $\mathcal{V}$ contains raw memory and one representative per transformation family (Section~\ref{sec:preliminary-results}), and all views share the same chunking, encoder (Qwen3-Embedding-0.6B~\citep{zhang2025qwen3}), and reader.
We compare against each fixed view and four memory systems: Mem0~\citep{chhikara2025mem0}, A-Mem~\citep{xu2026mem}, LightMem~\citep{fang2026lightmem}, and SimpleMem~\citep{liu2026simplemem}.
We use Qwen3-8B~\citep{yang2025qwen3} and Gemma3-4B~\citep{team2025gemma} as readers, and DeepSeek-V4.1-Flash~\citep{liu2024deepseek} as the offline judge.
Implementation details are given in Appendix~\ref{app:experiments}.

\subsection{Results and Analysis}

\noindent\textbf{\textsc{Main Results (RQ1):}} \textbf{\textit{LoCoMo.}}
We present our findings in Table~\ref{tab:main_results} with three observations.
\emph{(1) \method{} achieves the best average performance with both readers,} surpassing the strongest existing system by 3.32 F1 and 3.54 BLEU-1 with Qwen3-8B (SimpleMem) and by 2.14 F1 and 2.56 BLEU-1 with Gemma3-4B (LightMem).
\emph{(2) Routing outperforms any single view.}
\method{} exceeds the strongest fixed view by 1.85 and 1.48 F1.
Each fixed view fails on some category, whereas \method{} stays within 0.5 F1 of the best view on multi-hop, temporal, and single-hop questions, which cover 93.5\% of the test set.
\emph{(3) The remaining gaps reflect limited supervision.} The router is trained on only 233 questions, 13 of them open-domain; on that category \method{} trails the best fixed view by 3.8--4.1 F1, a gap that is not significant \mbox{on the 75 test questions.}
\begin{table}[t]
\centering
\small
\setlength{\tabcolsep}{6.2pt}
\renewcommand{\arraystretch}{1.08}
\begin{tabular}{lcccc}
\toprule
\textbf{Method} & \textbf{Profile} & \textbf{Social} & \textbf{Event} & \textbf{Dialogue} \\
\midrule
\textsc{Mem0} & \cellcolor{downC!45}21.13 & \cellcolor{downC!37}25.97 & \cellcolor{downC!36}28.59 & \cellcolor{downC!41}14.31 \\
\textsc{A-Mem} & \cellcolor{downC!12}\underline{35.16} & \cellcolor{downC!3}\underline{36.71} & \cellcolor{downC!7}\underline{37.68} & \cellcolor{downC!4}\underline{25.74} \\
\textsc{LightMem} & \cellcolor{downC!29}30.02 & \cellcolor{downC!41}24.73 & \cellcolor{downC!36}28.61 & \cellcolor{downC!40}14.56 \\
\textsc{SimpleMem} & \cellcolor{downC!23}31.90 & \cellcolor{downC!16}32.52 & \cellcolor{downC!13}35.87 & \cellcolor{downC!8}24.57 \\
\midrule
\textbf{\method{}} & \textbf{38.91} & \textbf{37.51} & \textbf{39.88} & \textbf{27.03} \\
\bottomrule
\end{tabular}
\caption{F1 on PerLTQA (Qwen3-8B) by memory type. Cells are shaded by how far they \colorbox{downC!30}{fall below} \method{}.}
\label{tab:category_results}
\end{table}

\begin{figure}[t]
    \centering
    \includegraphics[width=\linewidth]{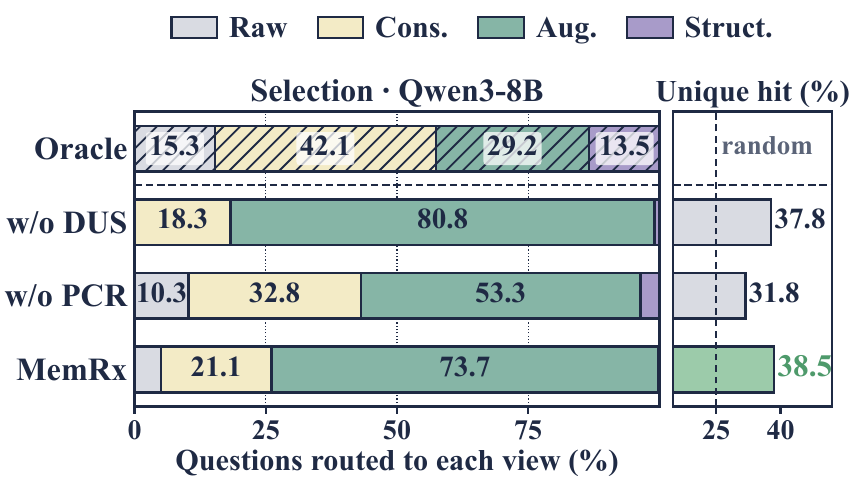}
    \caption{Selection distribution of each view and router hit rate on unique-winner questions.}
    \label{fig:route_dist}
\end{figure}

\begin{figure}[t]
    \centering
    \includegraphics[width=\linewidth]{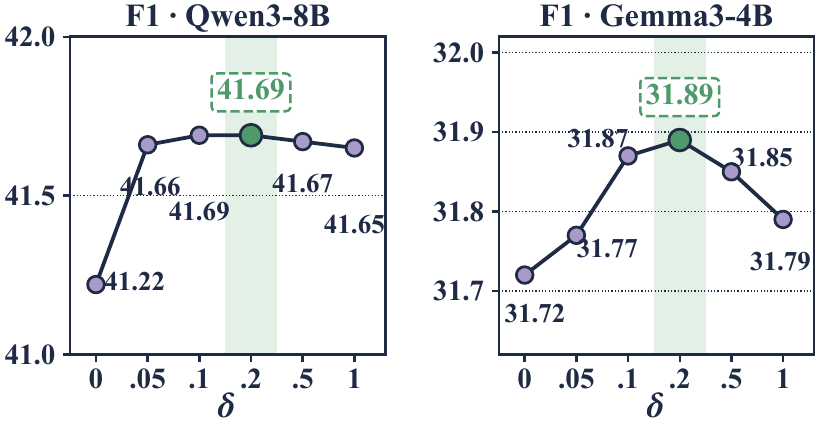}
    \caption{Sensitivity of F1 to $\delta$ (boxed: default $\delta=0.2$).}
    \label{fig:sensitivity}
\end{figure}

\noindent\textbf{\textit{PerLTQA.}}
\method{} exceeds Mem0, LightMem, and SimpleMem on all four memory types, by 2.46--7.01 F1 over the best of the three, and exceeds A-Mem by 0.80--3.75 F1 (Table~\ref{tab:category_results}).

\noindent\textbf{\textsc{Ablation Study (RQ2):}}
\label{sec:ablation}
We compare \method{} with two variants (Figure~\ref{fig:ablation}): \emph{w/o PCR} routes on the query embedding alone, and \emph{w/o DUS} trains on gold-answer F1 alone.
\emph{(1) PCR contributes with both readers.} Removing it lowers average F1 by 2.96 with Qwen3-8B and by 1.29 with Gemma3-4B, and the router then falls below the best fixed view with Qwen3-8B. \emph{(2) DUS matters for the stronger reader.} Removing DUS lowers average F1 by 0.47 with Qwen3-8B but by only 0.17 with Gemma3-4B. A plausible explanation is that the stronger reader often answers correctly under several views with different phrasings, where F1 differences do not reflect view quality and the judges supply the missing signal; the weaker reader is usually correct under one view, which F1 identifies.

\noindent\textbf{\textsc{Routing Analysis (RQ3):}}
\label{sec:routing-analysis}
Figure~\ref{fig:route_dist} compares each router's selections with the ground-truth view (highest $U_{q,v}$) on LoCoMo with Qwen3-8B, and reports the hit rate on questions with a unique best view.
\emph{(1) The optimal view is spread across all four views} (consolidation 42.1\%, augmentation 29.2\%, raw 15.3\%, structuring 13.5\%).
\emph{(2) \method{} concentrates on views that win reliably,} assigning 94.8\% of questions to consolidation or augmentation and only 0.2\% to structuring.
\emph{(3) Each ablation fails differently.}
w/o DUS moves further toward augmentation (80.8\% vs.\ 73.7\%) and never selects raw memory, approaching a fixed policy; w/o PCR spreads its selections more evenly but assigns them to the wrong queries, as its hit rate shows.
\emph{(4) Matching views to queries matters more than matching proportions.}
\method{} hits the unique best view 38.5\% of the time, versus 31.8\% for w/o PCR, 37.8\% for w/o DUS, and 25.0\% at random, although w/o PCR's distribution is closer to the ground truth.

\noindent\textbf{\textsc{Sensitivity to Hyperparams (RQ4):}}
\label{sec:sensitivity}
We vary the threshold $\delta\in\{0, 0.05, 0.1, 0.2, 0.5, 1\}$ in Equation~\ref{eq:anchored-utility} (Figure~\ref{fig:sensitivity}).
\emph{(1) \method{} is insensitive to $\delta$:} F1 varies by at most 0.47 with Qwen3-8B and 0.17 with Gemma3-4B, and every value exceeds the best fixed view. \emph{(2) Qwen3-8B benefits from the judge signal.} With F1-only targets ($\delta=0$) its F1 is lowest (41.22, against 41.65--41.69 for $\delta\ge0.05$). \emph{(3) Gemma3-4B changes little:} F1 stays within 31.72--31.89.

\section{Related Work}
\label{sec:related_work}

\noindent\textbf{Memory Transformations for LLM Agents.}
Long-term memory lets language agents reuse past interactions beyond a bounded context window~\citep{hatalis2023memory, tan2025membench}.
Since raw histories are redundant and fragmented~\citep{pan2025secom}, recent systems transform them before retrieval:
consolidation compresses histories via summarization and fact extraction~\citep{zhong2024memorybank, yang2026beyond},
augmentation attaches keywords, attributes, and contextual descriptions as retrieval cues~\citep{salama2025meminsight,xu2026mem},
and structuring links memories through temporal, semantic, and entity relations~\citep{wu2026gam,zhang2025bridging}.
Each family has its costs~\citep{yuan2026diagnosing}, yet existing systems apply one fixed transformation to all queries.

\noindent\textbf{Adaptive Routing for Language Models and Memory Systems.}
In LLM systems, adaptive routing decides which model should answer a query~\citep{chen2023frugalgpt,ong2025routellm}, how a multi-agent system should be configured~\citep{yue2025masrouter}, and whether and how to retrieve knowledge~\citep{jeong2024adaptive,li2024retrieval,asai2024self}.
Memory systems now make similar per-input decisions: what to store and how to categorize it~\citep{patel2025engram,hu2026memrouter,ye2026coevo}, which store or granularity to read from~\citep{xu2026single,huang2026ama}, and how much computation to spend on memory processing~\citep{mckee2026selroute}.
Different from previous works, \method{} instead routes among different transformation families.

\section{Conclusion}
\label{sec:conclusion}
This paper investigated when memory transformation benefits LLM agents and found substantial variation in utility across queries. Motivated by this finding, we proposed \method{}, which selects among raw and transformed memory views using probe-conditioned routing and dual-level utility supervision. Results on LoCoMo and PerLTQA support adaptive selection, and ablations support both components. Future work can extend this framework to compose multiple transformations and generalize to a broader range of view instantiations.

\section*{Limitations}
\method{} routes each query to exactly one view and does not compose transformations, so questions whose evidence no single view fully exposes benefit little; this is visible on multi-hop questions, where \method{} only matches or marginally improves over the best fixed view.
The routing state describes the shape of retrieval over raw memory but not how the reader uses the retrieved context, so the router cannot anticipate reader-side failures (Appendix~\ref{app:cases}, case~d).
Constructing the training targets requires executing every view and calling two LLM judges for each training query offline, a cost that grows with the number of candidate views.
Finally, our action space contains one representative instantiation per transformation family, and our evaluation covers two English conversational benchmarks, including a 10-character subset of PerLTQA, with two open-weight readers; other instantiations, domains, and readers are untested.

\bibliography{custom}

\appendix

\section{Case Studies}
\label{app:cases}

\begin{figure*}[t]
    \centering
    \includegraphics[width=0.85\linewidth]{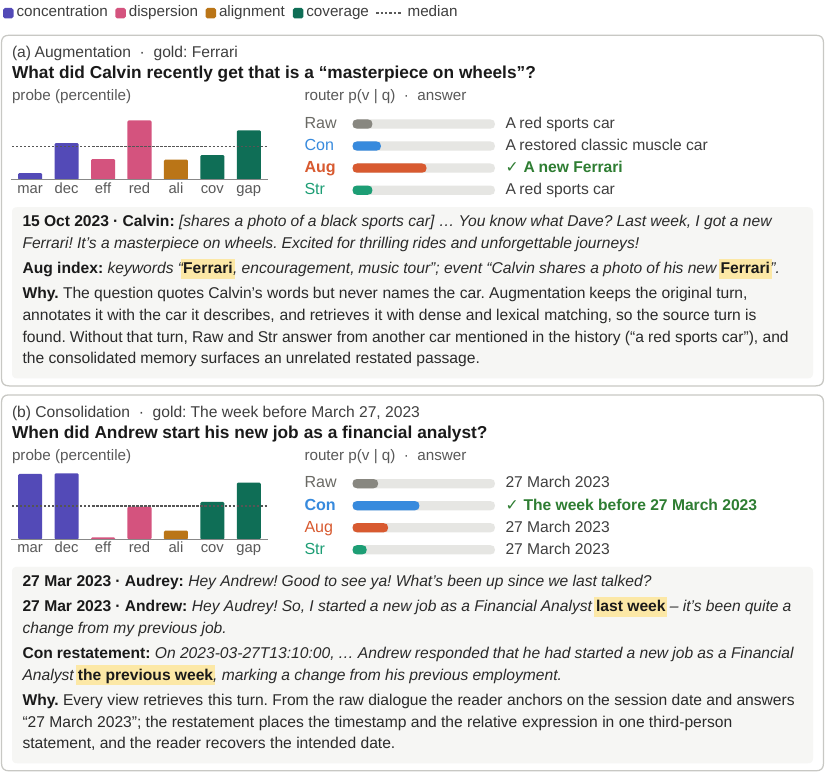}
    \caption{Cases in which \method{} selects the view that yields the correct answer.
    (a)~Augmentation retrieves a turn that the query paraphrases but never names.
    (b)~Consolidation resolves a relative temporal expression that every view retrieves but only the restatement makes explicit.
    Left: probe features as percentiles (dashed line: median). Right: $p_\theta(v\mid q)$ and the answer under each view.}
    \label{fig:case_success}
\end{figure*}

\begin{figure*}[t]
    \centering
    \includegraphics[width=0.85\linewidth]{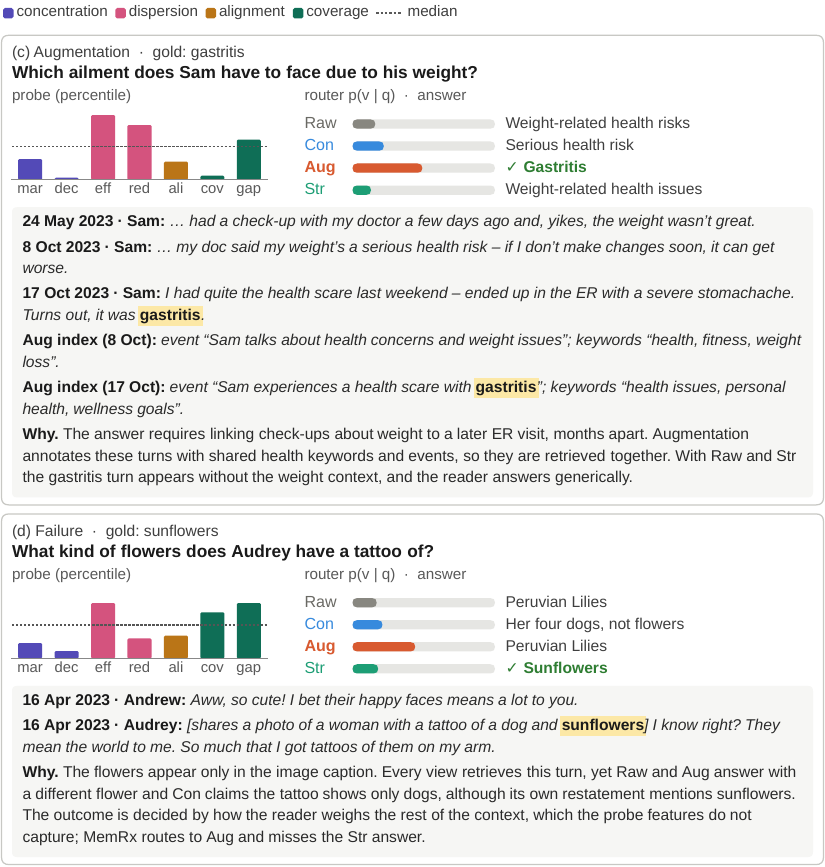}
    \caption{Further cases.
    (c)~Augmentation links turns about the same health issue that occur months apart.
    (d)~A failure: every view retrieves the evidence turn, the outcome depends on how the reader uses the remaining context, and \method{} selects augmentation although only structuring answers correctly.
    Layout as in Figure~\ref{fig:case_success}.}
    \label{fig:case_mixed}
\end{figure*}

Figures~\ref{fig:case_success} and~\ref{fig:case_mixed} show four LoCoMo test questions with Qwen3-8B as the reader.
Each panel shows the seven probe features $\phi_q$ as percentiles (left; dashed line: median), the routing distribution $p_\theta(v\mid q)$ with the answer under each view (right; \checkmark{} marks a match with the reference), and the evidence turns together with, where relevant, the entry in the winning view that exposes the answer (bottom).

\paragraph{(a) Evidence present but hard to retrieve.}
The query quotes Calvin (``masterpiece on wheels'') without naming the car.
The probe shows a very low margin, high redundancy, and a large coverage gap: no retrieved chunk stands out, the chunks overlap heavily, and none accounts for the query alone.
This is the pattern augmentation targets.
The attribute annotations add ``Ferrari'' as a keyword and an event, so the hybrid retriever surfaces the source turn; without it, the reader answers with a different car mentioned elsewhere.

\paragraph{(b) Evidence retrieved but misinterpreted.}
Margin and decay are near the top of their distributions: the evidence sits in a single, easily retrieved turn, and every view retrieves it.
The failure is one of interpretation: from the raw dialogue, the reader anchors on the session date and ignores ``last week.''
The consolidated restatement combines the timestamp and the relative expression in one third-person statement, from which the reader recovers the correct date.
When retrieval is not the bottleneck, a view helps through its representation of the evidence, and \method{} mostly \mbox{selects consolidation.}

\paragraph{(c) Evidence dispersed across sessions.}
The answer requires linking check-ups on Sam's weight in May and October to an emergency visit for gastritis later in October.
The probe shows a very high effective fraction and very low single-chunk coverage: retrieval mass is spread across many chunks, none of which covers the query.
Augmentation annotates these turns with shared health-related events and keywords, so they are retrieved together; under the raw and structuring views, the gastritis turn appears without its weight context and the reader answers generically.
Although dispersed evidence is the case structuring targets, shared annotations also act as implicit links, so the information needs served by the three families overlap.

\paragraph{(d) Failure: the outcome is decided by the reader.}
The answer (``sunflowers'') appears only in an image caption, and every view retrieves that turn.
Yet the raw and augmentation views yield a different flower, and consolidation claims the tattoo shows only dogs even though its own restatement mentions sunflowers.
The probe features describe the shape of retrieval, not how the reader uses the context, so they cannot identify the view under which the reader succeeds.
\method{} selects augmentation and assigns low probability to structuring, the only correct view, consistent with the routing analysis (Section~\ref{sec:routing-analysis}): structuring wins are narrow and it is rarely selected.
Adding reader-side signals to the routing state is a natural extension.

\section{Preliminary Study Details}
\label{app:prelim}

\paragraph{Setup.}
The preliminary study uses the test conversations of LoCoMo with Qwen3-8B as the reader, under the evaluation protocol of Table~\ref{tab:main_results}.
All seven views in $\mathcal{V}^{+}$ share the setup in Appendix~\ref{app:shared} and are constructed as in Appendices~\ref{app:consolidation}--\ref{app:structuring}.
Win, tie, and loss rates (Figure~\ref{fig:win_tie_loss}) use token-level F1; the pairwise comparison (Figure~\ref{fig:view_performance}) reports F1 and BLEU-1.
The oracle selects, per query, the view in $\mathcal{V}^{+}$ with the highest F1 and thus upper-bounds any router over this set.

\paragraph{Router baselines.}
\emph{Random} selects a view uniformly from $\mathcal{V}^{+}$.
\emph{Judge} gives DeepSeek-V3.1 the query and a one-sentence description of each view and asks for the most suitable view.
\emph{ICL} adds to the Judge prompt 8 training queries, each labeled with its best view.
\emph{Clf.}\ is a two-layer MLP over Qwen3-Embedding-0.6B query embeddings with one sigmoid output per view, trained with binary cross-entropy on per-view correctness labels from the training split; at test time it selects the view with the highest predicted probability of being correct, breaking ties in favor of raw memory.

\section{Memory Views}
\label{app:transformations}

This appendix specifies how each view is constructed and retrieved; all prompts are listed in Appendix~\ref{app:view-prompts}.
In the prompt listings, \slot{name} marks a slot filled at run time, and all other text, including JSON braces, is passed verbatim.

\subsection{Shared Setup}
\label{app:shared}

\paragraph{Raw chunks.}
The interaction history is segmented into windows of five dialogue turns with a one-turn overlap.
Each turn is rendered as \texttt{[\slot{timestamp}] \slot{speaker}: \slot{utterance}}, and turns are joined by newlines.
Each chunk records its source turn range and the date of its first turn; derived entries inherit this metadata, so every entry in every view traces back to the same source turns.
All transformations make one construction call per chunk.

\paragraph{Models.}
Memory construction uses Qwen3-8B with thinking mode disabled, served through an OpenAI-compatible endpoint.
The reader is Qwen3-8B or Gemma3-4B (Section~\ref{sec:experiment}).
Qwen3-Embedding-0.6B encodes entries and queries, and dense retrieval ranks entries by their cosine similarity to the query.

\paragraph{Retrieval and answer generation.}
Each view retrieves at most $K=20$ entries, which are passed to the reader in retrieval order, the $i$-th rendered as \texttt{[Context $i$]} followed by \texttt{Content: \slot{text}}.
All views share the reader prompt (adapted from SimpleMem), sampled at temperature $0.1$
with at most $1{,}024$ output tokens.
The \texttt{answer} field of the returned JSON is the prediction; if no parseable JSON is obtained within three attempts, the raw reply is used.
For questions without a reference answer (LoCoMo category~5), the reference is set to ``Not mentioned \mbox{in the conversation.''}

\subsection{Consolidation}
\label{app:consolidation}

Consolidation replaces raw text with LLM-generated restatements, which serve as both the retrieval index and the reader context.
Both variants require full names instead of pronouns and absolute instead of relative time expressions; these are generation requirements, not guarantees of lossless compression.
Construction uses temperature $0.1$ and up to three attempts per chunk, succeeding if at least one non-empty restatement is returned; otherwise the raw chunk is kept as a single entry, so no source material is dropped.

\begin{itemize}[leftmargin=*,itemsep=2pt,topsep=2pt]
    \item \textbf{Single-restatement (S-Str).} Each chunk maps to one dense, self-contained restatement of at most 110 words that keeps the stated facts, with dates at the precision of the speaker, and omits small talk, so the view has as many entries as raw memory. This is the consolidation \mbox{representative in $\mathcal{V}$.}
    \item \textbf{Fine-grained (S-FG).} Each chunk maps to one to three restatements; a chunk covering distinct topics may be split, provided the restatements jointly cover it. After deduplication, each restatement is indexed as a separate entry.
\end{itemize}

\subsection{Augmentation}
\label{app:augmentation}

Augmentation keeps one entry per chunk and appends LLM-generated annotations, one line per non-empty field (e.g.\ \texttt{Entities: a; b; c}).
The annotated text is used only for indexing; the reader sees the original chunk, so annotations change what is retrieved but not what is read.
Both prompts receive the chunk's conversation date and forbid unstated facts.
Construction uses temperature $0$ and up to two attempts, succeeding if a JSON object with at least one non-empty field is returned; otherwise the entry is left unannotated.

\paragraph{Attribute-based (A-Att).}
The model extracts entities (people, pets, places, organizations, objects, titles), events (one sentence per stated fact, with full names and absolute dates), temporal references (rewritten as absolute dates relative to the conversation date), and keywords (topical terms and synonyms that need not appear in the chunk).
Retrieval fuses dense and BM25 rankings over the annotated text by weighted reciprocal-rank fusion,
\begin{equation}
    \begin{aligned}
    s_{\mathrm{attr}}(m,q)
    ={}& \frac{0.7}{10+r_{\mathrm{dense}}(m,q)}\\
    &+ \frac{0.3}{10+r_{\mathrm{BM25}}(m,q)},
    \end{aligned}
\end{equation}
with one-based ranks; an entry absent from a ranking receives no contribution from it.
Each retriever contributes up to $\min\{N_v,\max(4K,10)\}$ candidates, where $N_v$ is the number of entries, and the top $K$ under the fused score are returned.
This is the augmentation representative in $\mathcal{V}$.

\paragraph{Note-based (A-Not).}
Following A-MEM, the model generates salient keywords, a one-sentence context, and categorical tags. The note is embedded jointly with the chunk, and retrieved densely.

\subsection{Structuring}
\label{app:structuring}

Structuring keeps the raw chunks and their embeddings and adds an undirected graph over chunks that is used only to rerank dense retrieval. The two variants differ in their edges.

\paragraph{Edges.}
\emph{Entity edges} link two chunks that share a normalized entity (lowercased, non-alphanumerics replaced by spaces, whitespace collapsed). Entities are extracted per chunk (temperature $0$, one attempt; a failed extraction yields none). To suppress hubs such as speaker names, an entity induces edges only if it occurs in between $2$ and $\max\{2,\lfloor 0.3n\rfloor\}$ of the $n$ chunks.
\emph{Semantic edges} link each chunk to its three nearest neighbors by embedding cosine similarity, symmetrized so an edge exists whenever either chunk selects the other.
The hybrid variant (G-Ent) uses both edge types and is the structuring representative in $\mathcal{V}$; the semantic variant (G-Sem) uses semantic edges only.

\paragraph{One-hop propagation.}
For query $q$, let $a_i$ be the cosine similarity between $q$ and chunk $m_i$, and let $\mathcal{S}_q$ be the ten highest-scoring chunks. Chunks are ranked by
\begin{equation}
    \begin{aligned}
    s_{\mathrm{graph}}(m_j,q)
    &= a_j + \gamma\, b_j,\\
    b_j &= \max\!\big(\{0\} \cup \{a_i : i\in\mathcal{S}_q,\\
    &\qquad\quad (i,j)\in\mathcal{E}\}\big),
    \end{aligned}
\end{equation}
where $\gamma=0.2$ and $b_j$ is the bonus that chunk $m_j$ receives from adjacent seeds.
Propagation is a single, non-iterated hop; chunks without an adjacent seed receive no bonus, and adjacent seeds may boost one another. Setting $\gamma=0$ recovers dense retrieval exactly. The top $K$ chunks are passed to the reader as original text.

\subsection{Prompts}
\label{app:view-prompts}

\begin{promptbox}{Reader prompt (all views)}
[System] You are a professional Q&A assistant. Extract concise answers from context. You must output valid JSON format.

[User]
Answer the user's question based on the provided context.

User Question: (*\slot{question}*)

Relevant Context:
(*\slot{assembled context}*)

Requirements:
1. First, think through the reasoning process
2. Then provide a very CONCISE answer (short phrase about core information)
3. Answer must be based ONLY on the provided context
4. All dates in the response must be formatted as 'DD Month YYYY' but you can output more or less details if needed
5. Return your response in JSON format

Output Format:
```json
{
  "reasoning": "Brief explanation of your thought process",
  "answer": "Concise answer in a short phrase"
}
```

Example:
Question: "When will they meet?"
Context: "Alice suggested meeting Bob at 2025-11-16T14:00:00..."

Output:
```json
{
  "reasoning": "The context explicitly states the meeting time as 2025-11-16T14:00:00",
  "answer": "16 November 2025 at 2:00 PM"
}
```

Now answer the question. Return ONLY the JSON, no other text.
\end{promptbox}

\begin{promptbox}{Consolidation: S-Str (abridged)}
[System] You are a professional information extraction assistant. Extract structured, unambiguous facts from conversations. Output valid JSON only.

[User]
Your task is to rewrite the following dialogues as a SINGLE memory entry that someone can later use to answer questions about what happened and WHEN it happened.

[Current Window Dialogues]
(*\slot{raw chunk}*)

[Requirements]
1. Start the entry with "On D Month YYYY," using the conversation date. Never use ISO timestamps or clock times.
2. **No relative time in the entry, same precision as what was said.** Words like yesterday, last week, last year, next month, ago must not appear; write the absolute form instead. Keep the precision of the speaker: a day stays a day ("yesterday" -> "on 13 March 2022"); (*\slot{likewise for weekdays, weeks, months and years, each with an example}*). Never drop (*\mbox{the time of an event.}*)
3. **Facts only, at most 110 words.** Keep every concrete fact: what each person did, has, likes, plans or decided, with names of people, places, organisations, pets, titles of books/songs/films, numbers, amounts, durations and reasons, copied exactly as written. Leave out greetings, thanks, compliments (*\mbox{and general encouragement.}*)
4. **No pronouns.** Use full names instead of he, she, they, it, this, that.

[Output Format]
Return a JSON array with EXACTLY ONE element. Fill "time_expressions" FIRST: one item for every relative time expression in the dialogues (yesterday, last week, last year, next month, last Friday, two days ago, ...), with the absolute form computed from the conversation date. Then write "lossless_restatement": every "absolute" value must appear in it word for word, next to the event it belongs to, and no relative time word may remain. Use straight double quotes (") only for the JSON itself; inside the text (*\mbox{use single quotes.}*)

(*\slot{format example from another conversation: one JSON object with conversation\_date, time\_expressions (pairs of said and absolute) and lossless\_restatement}*)

Now process the above dialogues. Return ONLY the JSON array (length 1), (*\mbox{no other explanations.}*)
\end{promptbox}

\begin{promptbox}{Consolidation: fine-grained (S-FG; same system prompt)}
Your task is to compress the following dialogues into memory entries that preserve every piece of information necessary to answer downstream questions.

[Current Window Dialogues]
(*\slot{raw chunk}*)

[Requirements]
1. Must write timestamps to the lossless restatement with format YYYY-MM-DDTHH:MM:SS.
2. **Complete Coverage**:  Ensure ALL information in the dialogues is captured.
3. **Force Disambiguation**: Absolutely PROHIBIT using pronouns (he, she, it, they, this, that) and relative time (yesterday, today, last week, tomorrow). Use full names and absolute ISO 8601 timestamps inline.
4. **Splitting**: If the dialogues cover several distinct topics or events, you may split them into 2-3 entries, each self-contained and covering one topic. Together the entries must still (*\mbox{cover ALL information.}*)

[Output Format]
Return a JSON array with 1-3 elements:

```json
[
  {
    "lossless_restatement": "Complete, dense, unambiguous restatement of one part of the window, including every relevant (*\mbox{fact and time stamp"}*)
  }
]
```

Now process the above dialogues. Return ONLY the JSON array (length 1-3), (*\mbox{no other explanations.}*)
\end{promptbox}

\begin{promptbox}{Augmentation: attribute-based (A-Att)}
Annotate this conversation excerpt with attributes that would help find it again later, when someone (*\mbox{asks a question about it.}*)

Conversation date: (*\slot{date}*)

Excerpt:
(*\slot{raw chunk}*)

Return a JSON object with exactly these fields (use [] when nothing applies):
{"entities": [], "events": [], "time": [], "keywords": []}

- entities: people (also by role, e.g. "Melanie's daughter"), pets, places, organizations, objects, titles mentioned.
- events: one short sentence per fact stated in the excerpt, with the full name of who it is about and the absolute date when it happened (e.g. "Alice adopted a dog named Rex in May 2023", "Bob ran a charity race on 20 May 2023"). Cover every fact, including small ones.
- time: every time reference rewritten as an absolute date computed from the conversation date (e.g. "last year" -> "2022", "yesterday" -> "7 May 2023", "last Saturday" -> "the Saturday (*\mbox{before 9 June 2023").}*)
- keywords: 3-8 topic words or synonyms someone might use to ask about this excerpt, including words that do not appear in it.

Do not add facts that are not stated. Return ONLY the JSON object.
\end{promptbox}

\begin{promptbox}{Augmentation: note-based (A-Not)}
Generate a structured analysis of the following conversation excerpt by:
1. Identifying the most salient keywords (focus on nouns, verbs and key concepts).
2. Writing one sentence of context: the main topic, the key points, and who is involved.
3. Creating relevant categorical tags (broad categories or themes, for classification).

Conversation date: (*\slot{date}*)

Excerpt:
(*\slot{raw chunk}*)

Return a JSON object:
{"keywords": ["...", "..."], "context": "one sentence", "tags": ["...", "..."]}

Keep keywords ordered from most to least important and do not add facts that are not stated. Return ONLY the JSON object.
\end{promptbox}

\begin{promptbox}{Structuring: entity extraction (G-Ent only)}
Extract all named entities (people, places, organizations, specific objects/events) from this dialogue excerpt.

Dialogue:
(*\slot{raw chunk}*)

Return a JSON array of entity name strings (deduplicated, singular canonical form). Return ONLY the JSON array.
\end{promptbox}

\section{Implementation Details of \method{}}
\label{app:memrx}
\label{app:view-descriptions}
\label{app:judge-prompts}
\label{app:experiments}

\paragraph{Training.}
Table~\ref{tab:hparams} lists the hyperparameters. All training runs on a single NVIDIA A100 GPU.

\begin{table}[t]
\centering
\small
\begin{tabular}{llc}
\toprule
\textbf{Component} & \textbf{Hyperparameter} & \textbf{Value} \\
\midrule
Probe          & Probe depth $K_p$                  & 20 \\
Routing state & Indicators in $\psi_q$ & 7 \\
Scorer         & Hidden dim.\ of $W_x, W_d$         & 32 \\
               & Layers of $g$                      & 3 \\
               & Dim.\ of $W_p, W_e$ & 8 \\
               & Initialization of $W_p$ & 0 \\
Supervision    & F1-spread threshold $\delta$       & 0.2 \\
               & Judge weight $\lambda$             & 0.5 \\
Optimization   & Optimizer                          & AdamW \\
               & Learning rate                      & $3\times10^{-3}$ \\
               & Weight decay                       & $10^{-4}$ \\
               & Epochs                             & 50 \\
               & Probe-branch penalty $\gamma$ & 1 \\
\bottomrule
\end{tabular}
\caption{Hyperparameters of \method{}.}
\label{tab:hparams}
\end{table}

\paragraph{Question-form descriptor.}
The descriptor $\psi_q$ (Equation~\ref{eq:routing-state}) consists of seven binary indicators, each set by a case-insensitive pattern on the question text (Table~\ref{tab:qform}). The patterns use no dataset-specific vocabulary and no category label, and a question may match several of them or none.

\begin{table}[t]
\centering
\small
\begin{tabular}{lp{0.68\linewidth}}
\toprule
\textbf{Indicator} & \textbf{Matches a question that} \\
\midrule
Time & starts with \emph{when}; or contains \emph{when did/was/is/does/do/will/were}, \emph{what date/year/month/day/time}, \emph{which year/month/day}, \emph{how long}, \emph{how many days/weeks/months/years}, or \emph{how old} \\
Person & starts with \emph{who} \\
Place & starts with \emph{where} \\
Reason & starts with \emph{why} \\
Quantity & starts with \emph{how many}, or contains \emph{how much} \\
Hypothetical & contains \emph{would}, \emph{likely}, or \emph{might} \\
Object & starts with \emph{what} \\
\bottomrule
\end{tabular}
\caption{The seven question-form indicators of $\psi_q$.}
\label{tab:qform}
\end{table}

\paragraph{View descriptions.}
The scorer (Equation~\ref{eq:scorer}) represents each view $v\in\mathcal{V}$ by the Qwen3-Embedding-0.6B embedding $e_{d_v}$ of a short description $d_v$, listed verbatim in Table~\ref{tab:view_descriptions}.

\begin{table*}[t]
\centering
\small
\renewcommand{\arraystretch}{1.2}
\begin{tabularx}{\linewidth}{l Y}
\toprule
\textbf{View} & \textbf{Description $d_v$} \\
\midrule
\raw{}         & Raw dialogue chunks kept verbatim, retrieved by dense similarity to the question. \\
\consolidate{} & Each chunk is compressed by an LLM into one dense, self-contained restatement with full names and absolute timestamps instead of pronouns and relative time. Compact; drops the original wording. \\
\augment{}     & Raw chunks kept verbatim, with LLM-generated entities, events, absolute dates and topic keywords appended for dense and keyword retrieval. Good when the question uses different words than the conversation or asks about a date. \\
\structure{}   & Raw chunks linked to chunks that share a rare entity and to their most similar chunks; the best semantic matches pass relevance to their linked chunks. Good for questions whose evidence is spread over related parts of the conversation. \\
\bottomrule
\end{tabularx}
\caption{View descriptions $d_v$ used by the scorer.}
\label{tab:view_descriptions}
\end{table*}

\paragraph{Judges.}
Both judges use DeepSeek-V4.1-Flash in non-thinking mode, return a binary verdict, and are not told which view produced their input; the judge score is the probability of the affirmative token.
The evidence judge receives $(q,y,\mathcal{C}^{(v)}_q)$ and the answer judge receives $(q,y,\hat{y}^{(v)}_q)$.

\begin{promptbox}{System prompt (both judges)}
You are a meticulous evaluator for a long-term conversational memory benchmark. You apply the grading rules you are given exactly, never use outside knowledge, and never explain yourself. Your reply always begins with a single verdict character: Y or N.
\end{promptbox}

\begin{promptbox}{Evidence judge}
You are auditing a memory retrieval system. A user asked a question about a long conversation between two people, and the system retrieved the context below from its memory. Decide whether the retrieved context, on its own, contains the evidence needed to arrive at the reference answer.

<question>
{question}
</question>

<reference_answer>
{gold}
</reference_answer>

<retrieved_context>
{ctx}
</retrieved_context>

Judging rules:
1. Sufficiency, not relevance. Answer Y only if a careful reader who sees nothing but this context could derive the reference answer. Mentioning the right people, topic, or event without the decisive detail is N.
2. Every part is required. If the answer combines several facts (several items, two events, a person and a date), every essential part must be supported. The parts may come from different context blocks. If any essential part (*\mbox{is missing, answer N.}*)
3. Dates and times. A date is supported if it is stated explicitly, or if it can be computed from a relative expression ("last Saturday", "two weeks ago") together with a timestamp shown in the context. A relative expression with no timestamp to anchor it is not enough.
4. Inference. Support may be indirect when the answer follows from what is stated through a short commonsense step (e.g., "she adopted a puppy" supports "she has a dog"). Answers that require outside knowledge, speculation, or unstated facts are not supported.
5. Unanswerable questions. If the reference answer says the information is not mentioned or not available, answer Y when the context contains nothing that would lead a reader to a specific answer, and N when it contains a statement that appears to answer the question.
6. Conflicts. If the context gives conflicting statements about the needed fact and does not make clear which one holds, answer N.
7. Ignore noise and form. Irrelevant, redundant, or reworded material does not make sufficient evidence insufficient. The number, order, and style of context blocks do not matter.

Reply with exactly one character: Y if the evidence is sufficient, N otherwise.
\end{promptbox}

\begin{promptbox}{Answer judge}
You are grading an answer produced by a question-answering system against a reference answer. The question is about a long conversation between two people. Decide whether the produced answer conveys the same information as (*\mbox{the reference answer.}*)

<question>
{question}
</question>

<reference_answer>
{gold}
</reference_answer>

<produced_answer>
{ans}
</produced_answer>

Grading rules:
1. Meaning, not wording. Ignore phrasing, word order, capitalization, punctuation, length, and whether the answer is a sentence or a short phrase. Synonyms and paraphrases match.
2. Dates and times. Different formats of the same date match ("7 May 2023", "2023-05-07", "May 7th, 2023"). A relative description matches only if it clearly denotes the same time as the reference. An answer coarser than the reference does not match ("2023" does not match "7 May 2023"); a finer answer consistent with a coarser reference does match.
3. Essential content. The produced answer must contain every essential element of the reference: for lists, every listed item (in any order); for who/what/when/where questions, the key entity, value, or time. Extra details are acceptable as long as they do not contradict the reference.
4. No hedging. If the produced answer lists several alternatives or stays noncommittal instead of committing to the reference answer, answer N.
5. Refusals. "Not mentioned", "unknown", or similar matches only when the reference also says the information is not available. When the reference says the information is not available, any (*\mbox{specific answer is N.}*)
6. Agreement only. Judge only whether the produced answer agrees with the reference. Do not use outside knowledge to decide whether either answer is true.

Reply with exactly one character: Y if the answers match, N otherwise.
\end{promptbox}

\section{Dataset Details}
\label{app:datasets}

\paragraph{LoCoMo.}
LoCoMo~\citep{maharana2024evaluating} contains 10 long multi-session dialogues between two speakers.
Following prior work~\citep{chhikara2025mem0,liu2026simplemem}, we evaluate on the multi-hop, temporal, open-domain, and single-hop categories and exclude the 446 adversarial questions (category~5), whose answers are \mbox{absent by construction.}

\paragraph{PerLTQA.}
PerLTQA~\citep{du2024perltqa} (English release, \texttt{en\_v2}) provides personal memories for 32 characters, each comprising profile attributes, social relationships, narrative events, and timestamped dialogues grounded in those events; questions are labeled by the memory type of their evidence, and we report results by type.
To reuse the LoCoMo pipeline unchanged, each character is converted into one chronological history: profile attributes, relationships, and events become narrator-style entries attributed to the protagonist, while dialogues keep their speakers and timestamps.
Because building all views and judge labels is costly, we use 10 characters with memory sizes comparable to a LoCoMo dialogue: after removing Chen Zhi, whose memory is a single 10-utterance dialogue, we keep the 10 with the fewest questions.

\paragraph{Splits.}
We split by conversation (LoCoMo) or character (PerLTQA) at a 2:1:7 train/val/test ratio, so the router never sees a test memory during training.
For LoCoMo, \texttt{conv-26} and \texttt{conv-30} are used for training, \texttt{conv-41} for validation, and the other seven for testing.
Tables~\ref{tab:data_stats} and~\ref{tab:perltqa_chars} summarize both datasets and the PerLTQA split.

\begin{table}[t]
\centering
\small
\setlength{\tabcolsep}{4.5pt}
\renewcommand{\arraystretch}{1.15}
\resizebox{\linewidth}{!}{%
\begin{tabular}{llrrrr}
\toprule
 & & \textbf{Train} & \textbf{Val} & \textbf{Test} & \textbf{Total} \\
\midrule
\multirow{9}{*}{\textbf{LoCoMo}}
 & \#Conversations & 2 & 1 & 7 & 10 \\
 & \#Sessions      & 38 & 32 & 202 & 272 \\
 & \#Utterances    & 788 & 663 & 4,431 & 5,882 \\
 & \#Words         & 18,447 & 16,165 & 99,160 & 133,772 \\
\cmidrule(lr){2-6}
 & \#Questions     & 233 & 152 & 1,155 & 1,540 \\
 & \quad Multi-hop   & 43 & 31 & 208 & 282 \\
 & \quad Temporal    & 63 & 27 & 231 & 321 \\
 & \quad Open-domain & 13 & 8 & 75 & 96 \\
 & \quad Single-hop  & 114 & 86 & 641 & 841 \\
\midrule
\multirow{12}{*}{\textbf{PerLTQA}}
 & \#Characters          & 2 & 1 & 7 & 10 \\
 & \#Profile attributes  & 30 & 14 & 100 & 144 \\
 & \#Relationships       & 15 & 9 & 64 & 88 \\
 & \#Events              & 39 & 25 & 167 & 231 \\
 & \#Dialogue sessions   & 38 & 24 & 168 & 230 \\
 & \#Utterances          & 578 & 373 & 2,596 & 3,547 \\
 & \#Words               & 18,265 & 11,414 & 78,672 & 108,351 \\
\cmidrule(lr){2-6}
 & \#Questions     & 421 & 224 & 1,552 & 2,197 \\
 & \quad Profile       & 16 & 12 & 86 & 114 \\
 & \quad Social Rel.   & 43 & 17 & 129 & 189 \\
 & \quad Events        & 229 & 98 & 672 & 999 \\
 & \quad Dialogues     & 133 & 97 & 665 & 895 \\
\bottomrule
\end{tabular}%
}
\caption{Dataset statistics by split. Words are whitespace-delimited tokens of the memory content.}
\label{tab:data_stats}
\end{table}

\begin{table*}[t]
\centering
\small
\setlength{\tabcolsep}{3.8pt}
\renewcommand{\arraystretch}{1.1}
\begin{tabular}{llrrrr rrrrr}
\toprule
\textbf{Split} & \textbf{Character} & \textbf{Ev.} & \textbf{Sess.} & \textbf{Utt.} & \textbf{Words}
 & \textbf{Pro.} & \textbf{Soc.} & \textbf{Evt.} & \textbf{Dlg.} & \textbf{All} \\
\midrule
\multirow{2}{*}{Train}
 & Kong Tingting & 16 & 18 & 255 & 8,536  & 3  & 23 & 133 & 57  & 216 \\
 & Xu Jia        & 23 & 20 & 323 & 9,729  & 13 & 20 & 96  & 76  & 205 \\
\midrule
Val
 & Li Hua        & 25 & 24 & 373 & 11,414 & 12 & 17 & 98  & 97  & 224 \\
\midrule
\multirow{7}{*}{Test}
 & Zhang Xiaohong & 23 & 21 & 344 & 11,539 & 13 & 17 & 77  & 95  & 202 \\
 & Sun Xiaoming   & 23 & 23 & 359 & 11,232 & 13 & 21 & 91  & 85  & 210 \\
 & Zhou Ting      & 23 & 23 & 373 & 10,350 & 14 & 15 & 104 & 81  & 214 \\
 & Wang Ming      & 23 & 27 & 361 & 10,321 & 13 & 13 & 108 & 85  & 219 \\
 & Liu Liang      & 23 & 21 & 354 & 11,024 & 11 & 18 & 103 & 99  & 231 \\
 & Yang Wei       & 25 & 24 & 367 & 11,046 & 11 & 22 & 99  & 105 & 237 \\
 & Zhao Li        & 27 & 29 & 438 & 13,160 & 11 & 23 & 90  & 115 & 239 \\
\bottomrule
\end{tabular}
\caption{PerLTQA characters used in our experiments.
Ev.: events; Sess.: dialogue sessions; Utt.: utterances.
Question columns: Pro.\ (profile), Soc.\ (social relationship), Evt.\ (event), Dlg.\ (dialogue).}
\label{tab:perltqa_chars}
\end{table*}

\section{Additional Experiments}
\label{app:additional}

This appendix extends the experiments of the main text and follows their order.
After describing the evaluation protocol (\S\ref{app:protocol}), we revisit the oracle headroom of the preliminary study (\S\ref{app:headroom}), extend the main comparison with further baselines (\S\ref{app:extended-results}), ablate the design choices of PCR and DUS (\S\ref{app:pcr-analysis} and \S\ref{app:dus-analysis}), and report the cost of \method{} (\S\ref{app:cost}).
All results are on the LoCoMo test split.

\subsection{Evaluation Protocol}
\label{app:protocol}

Token-level F1 and BLEU-1 are sensitive to wording.
In this appendix we therefore also report \emph{judge accuracy} (JA): the percentage of test questions whose answer is accepted by the DeepSeek answer judge of Appendix~\ref{app:judge-prompts}, which compares the meaning of the answer with the reference.
Like F1, JA is macro-averaged over the four question categories.

\subsection{Oracle Headroom and Decoding Noise}
\label{app:headroom}

The preliminary study (Section~\ref{sec:preliminary-results}) motivates routing with the gap between the best fixed view and an oracle that selects the best view per query.
Because that oracle is defined by F1, part of its gain could come from selecting the luckiest wording among answers that are equally correct.
We examine \mbox{this in two ways.}

First, we recompute the oracle over the four views in $\mathcal{V}$ on the test split and score it with judge accuracy.
It reaches 50.63 F1 and 57.54 JA with Qwen3-8B and 42.44 F1 and 51.41 JA with Gemma3-4B (Table~\ref{tab:judge_acc}), that is, 17.92 and 19.74 JA above \raw{}, so the headroom persists under a wording-invariant metric.

\begin{figure}[t]
    \centering
    \includegraphics[width=\linewidth]{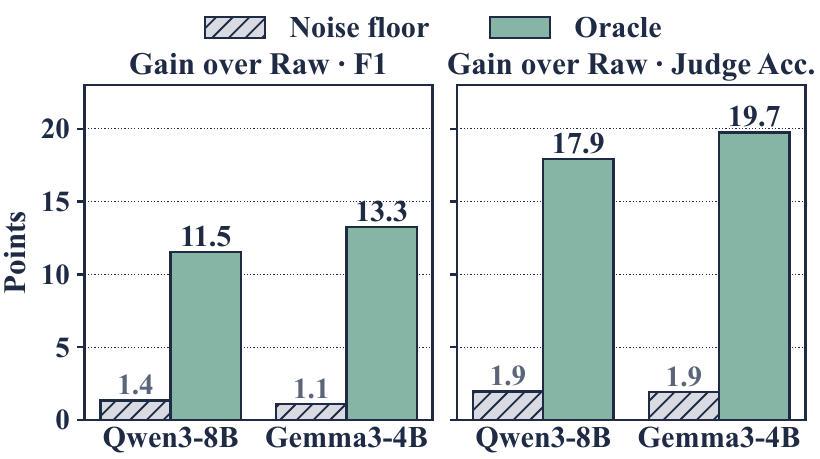}
    \caption{Gain over \raw{} (points) of the four-view oracle and of the decoding-noise floor, which answers twice from the same \raw{} context and \mbox{keeps the better answer.}}
    \label{fig:noise_floor}
\end{figure}

Second, we estimate how much of this gain could be explained by decoding variance alone.
We run \raw{} twice on the identical retrieved context (temperature $0.1$) and keep the better of the two answers per question.
This noise floor gains 1.35 F1 and 1.95 JA over a single \raw{} run with Qwen3-8B, and 1.11 F1 and 1.91 JA with Gemma3-4B (Figure~\ref{fig:noise_floor}).
The oracle gain is 8.5 (F1) and 9.2 (JA) times the noise floor with Qwen3-8B, and 11.9 and 10.3 times with Gemma3-4B.
Since the oracle chooses among four answers and the noise floor among two, this comparison bounds the contribution of decoding variance rather than removing it exactly; most of the headroom nevertheless reflects complementarity between views.

\begin{table*}[t]
\centering
\small
\setlength{\tabcolsep}{7pt}
\renewcommand{\arraystretch}{1.08}
\begin{tabular}{llcccc}
\toprule
 & & \multicolumn{2}{c}{\textbf{Qwen3-8B}} & \multicolumn{2}{c}{\textbf{Gemma3-4B}} \\
\cmidrule(lr){3-4}\cmidrule(lr){5-6}
\textbf{Group} & \textbf{Method} & \textbf{F1} & \textbf{JA} & \textbf{F1} & \textbf{JA} \\
\midrule
\multirow{4}{*}{Memory systems}
 & \textsc{Mem0}      & \cellcolor{downC!45}27.57 & \cellcolor{downC!45}24.51 & \cellcolor{downC!39}22.24 & \cellcolor{downC!45}13.88 \\
 & \textsc{A-Mem}     & \cellcolor{downC!45}30.40 & \cellcolor{downC!45}19.26 & \cellcolor{downC!29}24.03 & \cellcolor{downC!45}15.78 \\
 & \textsc{LightMem}  & \cellcolor{downC!25}34.74 & \cellcolor{downC!45}30.36 & \cellcolor{upC!3}29.75 & \cellcolor{downC!44}23.81 \\
 & \textsc{SimpleMem} & \cellcolor{downC!4}38.37 & \cellcolor{downC!24}35.40 & \cellcolor{downC!18}26.02 & \cellcolor{downC!45}22.85 \\
\midrule
\multirow{5}{*}{Fixed views}
 & \raw{} (dense)            & 39.10 & 39.62 & 29.18 & 31.67 \\
 & \raw{} + hybrid retriever & \cellcolor{upC!8}40.61 & \cellcolor{upC!13}41.96 & \cellcolor{upC!10}30.91 & \cellcolor{upC!22}35.52 \\
 & \consolidate{}            & \cellcolor{downC!5}38.19 & \cellcolor{upC!17}42.65 & \cellcolor{upC!7}30.41 & \cellcolor{upC!22}35.58 \\
 & \augment{} (hybrid)       & \cellcolor{upC!4}39.84 & \cellcolor{upC!7}40.86 & \cellcolor{upC!6}30.22 & \cellcolor{upC!19}34.99 \\
 & \structure{}              & 38.89 & \cellcolor{upC!2}39.95 & \cellcolor{upC!3}29.68 & \cellcolor{downC!4}30.97 \\
\midrule
Multi-view fusion
 & RRF over four views       & 39.26 & 39.54 & \cellcolor{upC!2}29.45 & 31.51 \\
\midrule
\multirow{5}{*}{Routers}
 & SelRoute                    & \cellcolor{upC!7}40.42 & \cellcolor{upC!22}43.62 & \cellcolor{upC!11}31.08 & \cellcolor{upC!33}37.62 \\
 & Adaptive-RAG                & 39.08 & 39.62 & 28.93 & \cellcolor{downC!6}30.69 \\
 & \method{} w/o PCR           & \cellcolor{downC!2}38.73 & \cellcolor{upC!11}41.66 & \cellcolor{upC!8}30.60 & \cellcolor{upC!22}35.56 \\
 & \method{} w/o DUS            & \cellcolor{upC!12}41.22 & \cellcolor{upC!25}44.07 & \cellcolor{upC!14}31.72 & \cellcolor{upC!38}\textbf{38.41} \\
\cmidrule(lr){2-6}
 & \textbf{\method{}}          & \cellcolor{upC!15}\textbf{41.69} & \cellcolor{upC!33}\textbf{45.49} & \cellcolor{upC!15}\textbf{31.89} & \cellcolor{upC!38}38.40 \\
\midrule
\textit{\color{black!45}Upper bound} & \textit{\color{black!45}Oracle over four views} & \textit{\color{black!45}50.63} & \textit{\color{black!45}57.54} & \textit{\color{black!45}42.44} & \textit{\color{black!45}51.41} \\
\bottomrule
\end{tabular}
\caption{Extended comparison on the LoCoMo test split: F1 and judge accuracy (JA, \%) for memory systems, fixed views, multi-view fusion, and routers over the four views in $\mathcal{V}$.
\textbf{Bold}: best in each column, excluding the oracle. ``--'': not measured.
 Cells are shaded by how far they \colorbox{downC!30}{fall below} or \colorbox{upC!30}{rise above} \raw{} (dense).}
\label{tab:judge_acc}
\end{table*}

\subsection{Extended Main Results}
\label{app:extended-results}

Table~\ref{tab:judge_acc} extends the main comparison (Table~\ref{tab:main_results}) in two directions: it adds judge accuracy for all methods, and it adds baselines that isolate where the gain of \method{} comes from.

\paragraph{Judge accuracy.}
The ranking under judge accuracy agrees with that under F1.
\method{} is above every fixed view of $\mathcal{V}$ and above all four memory systems on both metrics and with both readers, by 2.84 JA over the best fixed view with Qwen3-8B and 2.82 JA with Gemma3-4B.
The gain reported in the main text is therefore not a wording artifact.

\paragraph{Retrieval control for raw memory.}
\augment{} is retrieved with the hybrid dense--sparse retriever of Appendix~\ref{app:augmentation}, whereas \raw{} uses dense retrieval, so the comparison between them confounds the transformation with the retriever.
We therefore rerun \raw{} with the same hybrid retriever.
Hybrid retrieval alone raises \raw{} from 39.10 to 40.61 F1 with Qwen3-8B and from 29.18 to 30.91 F1 with Gemma3-4B, which makes it the strongest fixed pipeline: under the same retriever, hybrid \raw{} is 0.5--1.1 points above \augment{} on both metrics and with both readers, so the advantage of \augment{} over dense \raw{} is due to lexical matching.
\method{} exceeds hybrid \raw{} by 1.08 F1 and 3.53 JA with Qwen3-8B and by 0.98 F1 and 2.88 JA with Gemma3-4B, so its gain does not reduce to the choice of retriever.

\paragraph{Multi-view fusion.}
Once all views are built, an alternative to selecting one is to retrieve from all four and merge the results into the same 20-entry budget with reciprocal-rank fusion (RRF).
\method{} is above RRF fusion by 2.43 F1 and 5.95 JA with Qwen3-8B and by 2.44 F1 and 6.89 JA with Gemma3-4B.
Views often disagree on a query (Figure~\ref{fig:win_tie_loss}), so pooling them can crowd out the entries of the best view; fusion also queries every index for every question, which roughly doubles retrieval latency (\S\ref{app:cost}).

\paragraph{Other routers.}
Finally, we compare with two existing routing approaches, each applied to the same four views and readers.
\emph{SelRoute}~\citep{mckee2026selroute} routes by query type using regular expressions.
\emph{Adaptive-RAG}~\citep{jeong2024adaptive} routes by a query-complexity classifier.
\method{} is above SelRoute and Adaptive-RAG on both metrics \mbox{with both readers.}

\subsection{Analysis of Probe-Conditioned Routing}
\label{app:pcr-analysis}

The main ablation (Section~\ref{sec:ablation}) removes PCR as a whole.
Here we examine its individual design choices, from the action space to the representation of views and of the query, and then test the probe under weak raw retrieval.
Table~\ref{tab:view_set} \mbox{summarizes the first three.}

\begin{table}[t]
\centering
\small
\setlength{\tabcolsep}{2.2pt}
\renewcommand{\arraystretch}{1.1}
\begin{tabular}{lcc}
\toprule
\textbf{Variant} & \textbf{Qwen3-8B} & \textbf{Gemma3-4B} \\
\midrule
\multicolumn{3}{l}{\emph{Action space}} \\
Seven views ($\mathcal{V}^{+}$)  & 41.37 & 31.63 \\
\midrule
\multicolumn{3}{l}{\emph{View representation}} \\
Neutral names (View A--D)        & 41.51 & 31.63 \\
One-hot (no description)         & 41.57 & 31.69 \\
\midrule
\multicolumn{3}{l}{\emph{Query representation}} \\
$\psi_q$ + query embedding       & 38.71 & 30.64 \\
\midrule
\textbf{\method{}}               & \textbf{41.69} & \textbf{31.89} \\
\bottomrule
\end{tabular}
\caption{F1 for design choices of the router. \method{} uses four views and the descriptions of Table~\ref{tab:view_descriptions}. The best fixed view reaches 39.84 (Qwen3-8B) and 30.41 (Gemma3-4B) F1.}
\label{tab:view_set}
\end{table}

\paragraph{Action space.}
\method{} routes over one representative per transformation family.
Routing over all seven views of the preliminary study still exceeds the best fixed view but is slightly below the four-view router (by 0.32 and 0.26 F1): near-duplicate views of the same family split the probability mass, and the offline construction cost doubles.

\paragraph{View representation.}
The scorer represents each view by the embedding of a description (Table~\ref{tab:view_descriptions}), and these descriptions mention when a view tends to help, which could encode part of the routing decision by hand.
Replacing them with neutral names or with one-hot vectors lowers F1 by at most 0.26 with either reader.
Both variants remain above the best fixed view with both readers, so the descriptions are not what makes routing work.
The router therefore learns view utility mainly from the training targets, in line with the preliminary study, where an LLM given such descriptions routes every query to a single view (Section~\ref{sec:preliminary-results}).

\paragraph{Query representation.}
The routing state describes the query by its form $\psi_q$ and omits its dense embedding $e_q$.
Concatenating $e_q$ to $\psi_q$ in the scorer lowers F1 to 38.71 with Qwen3-8B and 30.64 with Gemma3-4B (Table~\ref{tab:view_set}), the level of the router that uses the embedding alone (38.73 and 30.60; \method{} w/o PCR in Table~\ref{tab:judge_acc}) and, with Qwen3-8B, below the best fixed view.
With 233 training queries, the high-dimensional embedding dominates the form indicators and the router fits the topics of the training conversations.

\paragraph{Robustness to weak raw retrieval.}
The probe is taken on raw memory only, so its features could become uninformative when raw retrieval is poor.
We test this in two settings.
On the quartile of test questions with the lowest top-1 probe similarity ($r_1\in[0.363,0.619]$, $n=289$), \method{} routes 71\% of questions to \augment{} with Qwen3-8B (57\% with Gemma3-4B) and exceeds \raw{} by 0.66 F1 with Qwen3-8B (38.87 vs.\ 38.21) and by 2.45 F1 with Gemma3-4B (29.12 vs.\ 26.67), so routing remains useful when raw retrieval is weak.
We further rewrite all 1,155 test queries so that content words are replaced while the meaning is preserved, which reduces their lexical overlap with the original queries to 0.43.
Without retraining, \method{} remains above the fixed views (Table~\ref{tab:paraphrase}), by 0.66 F1 with Qwen3-8B and 1.76 F1 with Gemma3-4B over the best fixed view.

\begin{table}[t]
\centering
\small
\setlength{\tabcolsep}{6pt}
\begin{tabular}{lcc}
\toprule
\textbf{Method} & \textbf{Qwen3-8B} & \textbf{Gemma3-4B} \\
\midrule
\raw{}      & 32.53 & 25.60 \\
\consolidate{} & \cellcolor{upC!7}32.99 & \cellcolor{upC!12}26.39 \\
\augment{}  & \cellcolor{upC!11}33.24 & \cellcolor{upC!2}25.73 \\
\structure{} & \cellcolor{downC!3}32.36 & \cellcolor{downC!15}24.63 \\
\midrule
\textbf{\method{}} & \cellcolor{upC!21}\textbf{33.90} & \cellcolor{upC!38}\textbf{28.15} \\
\bottomrule
\end{tabular}
\caption{F1 on paraphrased LoCoMo test queries (lexical overlap with the original queries: 0.43). The router is not retrained. Cells are shaded by how far they \colorbox{downC!30}{fall below} or \colorbox{upC!30}{rise above} \raw{}.}
\label{tab:paraphrase}
\end{table}

\subsection{Analysis of Dual-Level Utility Supervision}
\label{app:dus-analysis}

The main ablation replaces DUS with F1-only training.
Here we separate its components, examine the two choices in the anchored utility of Equation~\ref{eq:anchored-utility}, extend the sensitivity analysis of Section~\ref{sec:sensitivity} to the judge weight $\lambda$, and assess the reliability of the judges on which DUS depends.

\begin{table}[t]
\centering
\small
\setlength{\tabcolsep}{3.2pt}
\renewcommand{\arraystretch}{1.1}
\begin{tabular}{lcccc}
\toprule
 & \multicolumn{2}{c}{\textbf{Qwen3-8B}} & \multicolumn{2}{c}{\textbf{Gemma3-4B}} \\
\cmidrule(lr){2-3}\cmidrule(lr){4-5}
\textbf{Training target} & \textbf{F1} & \textbf{JA} & \textbf{F1} & \textbf{JA} \\
\midrule
\multicolumn{5}{l}{\emph{Components in isolation}} \\
F1 only (w/o DUS)             & \cellcolor{downC!11}41.22 & \cellcolor{downC!32}44.07 & \cellcolor{downC!4}31.72 & 38.41 \\
Evidence judge ($\lambda{=}1$)          & \cellcolor{downC!9}41.28 & \cellcolor{downC!18}44.70 & \cellcolor{downC!6}31.62 & \cellcolor{downC!7}38.09 \\
Answer judge ($\lambda{=}0$)            & \cellcolor{downC!6}41.42 & \cellcolor{downC!7}45.17 & \cellcolor{downC!45}29.60 & \cellcolor{downC!45}35.59 \\
Both judges ($\lambda{=}0.5$)           & \cellcolor{downC!4}41.51 & \cellcolor{downC!3}45.35 & \cellcolor{downC!7}31.56 & 38.34 \\
\midrule
\multicolumn{5}{l}{\emph{Alternative forms of the full target}} \\
Top-2 F1 gap                            & \cellcolor{downC!4}41.51 & \textbf{45.50} & \cellcolor{downC!6}31.64 & 38.42 \\
Hard verdicts                           & \cellcolor{downC!3}41.55 & \cellcolor{downC!4}45.33 & \cellcolor{downC!3}31.77 & \cellcolor{upC!4}\textbf{38.56} \\
\midrule
\textbf{DUS} ($\lambda{=}0.5$, $\delta{=}0.2$) & \textbf{41.69} & 45.49 & \textbf{31.89} & 38.40 \\
\bottomrule
\end{tabular}
\caption{Variants of the training target; judge-only rows use no F1 anchor ($\delta=\infty$). Shading: \colorbox{downC!30}{below} or \colorbox{upC!30}{above} full DUS.}
\label{tab:dus_variants}
\end{table}

\paragraph{Components.}
Table~\ref{tab:dus_variants} (top) trains the router on each signal in isolation.
With Qwen3-8B, either judge alone matches or improves on F1-only training (41.28 and 41.42 vs.\ 41.22 F1; +0.63 and +1.10 JA), and using both judges is better still (41.51 F1, 45.35 JA).
With Gemma3-4B, the answer judge alone falls below the best fixed view (29.60 F1), consistent with F1 remaining an informative anchor for the weaker reader (Section~\ref{sec:sensitivity}), while targets that include the evidence judge stay within 0.16 F1 of F1-only training.
Combining both judges with the F1 anchor gives the best F1 with both readers and is within 0.2 JA of the best variant.

\paragraph{Form of the anchored utility.}
Equation~\ref{eq:anchored-utility} sets $\alpha_q$ from the spread between the highest and the lowest F1 across views, so a single poor view can enlarge the spread even when the two best views tie.
Replacing the spread with the gap between the two highest F1 values lowers F1 by at most 0.25 and changes JA by at most 0.02 (Table~\ref{tab:dus_variants}, bottom).
The judge scores themselves can be taken as affirmative-token probabilities or as binary verdicts; training on binary verdicts changes F1 by at most 0.14 and JA by at most 0.16.

\paragraph{Sensitivity to $\lambda$.}
We vary $\lambda\in\{0,0.25,0.5,0.75,1\}$, the weight of the evidence judge relative to the answer judge in Equation~\ref{eq:judge-utility}.
F1 varies by at most 0.31 with Qwen3-8B and 0.09 with Gemma3-4B, and judge accuracy with Qwen3-8B stays between 45.04\% and 45.54\%.
For every value, \method{} exceeds the best fixed view, by 1.60--1.91 F1 with Qwen3-8B and by 1.40--1.49 F1 with Gemma3-4B.

\begin{table}[t]
\centering
\small
\setlength{\tabcolsep}{4.5pt}
\renewcommand{\arraystretch}{1.1}
\begin{tabular}{lcccc}
\toprule
 & \multicolumn{2}{c}{\textbf{Answer}} & \multicolumn{2}{c}{\textbf{Evidence}} \\
\cmidrule(lr){2-3}\cmidrule(lr){4-5}
\textbf{Pair} & Agr. & $\kappa$ & Agr. & $\kappa$ \\
\midrule
V3.1 vs.\ reference       & 82.0 & 0.65 & 62.5 & 0.22 \\
V4.1-Flash vs.\ reference & 93.5 & 0.87 & 66.0 & 0.34 \\
V3.1 vs.\ V4.1-Flash      & 85.5 & 0.71 & 70.5 & 0.41 \\
\bottomrule
\end{tabular}
\caption{Raw agreement (\%) and Cohen's $\kappa$ between judges on 200 (question, view) pairs.}
\label{tab:judge_agreement}
\end{table}

\paragraph{Reliability of the judges.}
DUS depends on the verdicts of an LLM judge, so we check them against an independent reference.
We sample 200 (question, view) pairs, 50 per view, and have a stronger model, Claude Fable 5.2, label them with the same rubrics and without access to our judge outputs; we additionally run DeepSeek-V4.1-Flash as a second judge (Table~\ref{tab:judge_agreement}).
The reference is itself a model rather than a human annotator.
For the answer judge, agreement with the reference is substantial ($\kappa=0.65$ for DeepSeek-V3.1 and $0.87$ for DeepSeek-V4.1-Flash).
For the evidence judge, agreement is lower ($\kappa=0.22$ and $0.34$), and the disagreements are almost entirely one-directional: in 66 of 75 disagreements for DeepSeek-V3.1 and in all 68 for DeepSeek-V4.1-Flash, the reference judges the context sufficient while our judge does not.
The reference marks 81.5\% of contexts as sufficient, against 53.0\% and 47.5\% for the two DeepSeek judges.
The evidence judge is therefore conservative: when it accepts a context, the reference almost always agrees, but it rejects contexts from which a stronger model can still derive it.

\subsection{Cost}
\label{app:cost}

\paragraph{Offline.}
Each transformed view requires 1,475 construction calls over the ten LoCoMo conversations, one per chunk, and \raw{} requires none.
Any method that uses several views, including fusion, pays this cost.
Training the router additionally requires target utilities for the 233 training questions, which amounts to 932 reader calls and 1,864 single-token judge calls.

\begin{figure}[!htb]
    \centering
    \includegraphics[width=0.8\linewidth]{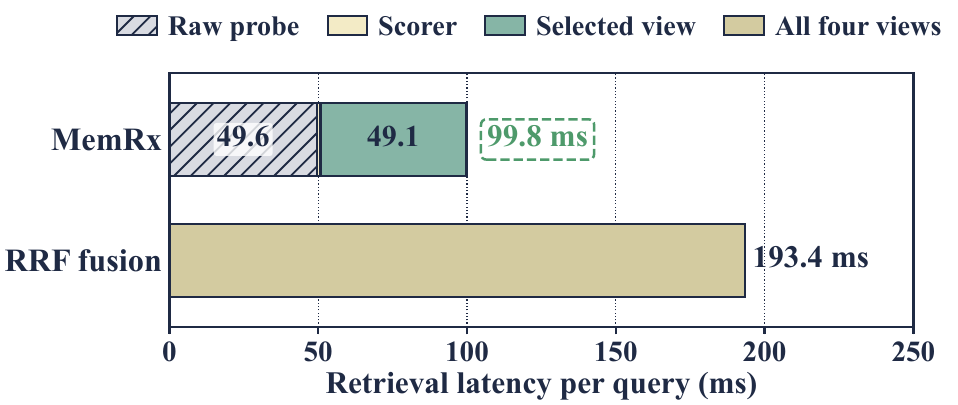}
    \caption{Online retrieval latency per query.}
    \label{fig:latency}
\end{figure}

\paragraph{Online.}
Per query, \method{} spends 49.61\,ms on the raw probe, 1.12\,ms on the scorer, and 49.11\,ms on retrieval from the selected view, 99.84\,ms in total (Figure~\ref{fig:latency}).
RRF fusion queries all four indices and takes 193.38\,ms.
Both use a single reader call, with about 3,360 context tokens for \method{} and 3,510 for RRF fusion.

\end{document}